\documentclass[11pt,a4paper]{article}

\usepackage[utf8]{inputenc}
\usepackage[T1]{fontenc}
\usepackage{lmodern}
\usepackage[margin=2.5cm]{geometry}
\usepackage{amsmath,amssymb,amsthm}
\usepackage{mathtools}
\usepackage{booktabs}
\usepackage{array}
\usepackage{multirow}
\usepackage{xcolor}
\usepackage{tikz}
\usetikzlibrary{arrows.meta,positioning,calc}
\usepackage{pgfplots}
\pgfplotsset{compat=1.18}
\usepackage{algorithm}
\usepackage{algpseudocode}
\usepackage{caption}
\usepackage[natbibapa]{apacite}
\usepackage[hidelinks]{hyperref}
\usepackage{dirtytalk}
\usepackage{soul}
\usepackage{authblk}
\setcitestyle{square}

\numberwithin{equation}{section}

\theoremstyle{definition}
\newtheorem{definition}{Definition}[section]

\theoremstyle{plain}
\newtheorem{proposition}[definition]{Proposition}
\theoremstyle{remark}

\newcommand{\R}{\mathbb{R}}

\newcommand{\caseref}[1]{\hyperref[subsec:case#1]{Case~#1}}

\title{Parametric Humans: A Psychologically Grounded Model\\ of Human Personalities for Large Language Models}
\author[1]{Jorge E. León\thanks{E-mail: jorgleon@alumnos.uai.cl}}
\author[2]{Thomas Wachter}
\affil[1]{VitiScience, Santiago, Chile}
\affil[2]{National Center for Artificial Intelligence (CENIA), Santiago, Chile}
\date{\today}

\begin{document}
\maketitle

\begin{abstract}
Large language models (LLMs) are increasingly used to simulate people (as participants in social-science studies, as characters in games and training scenarios, and as agents in simulated societies).
In most of this work, a person is a short description in a prompt, and whatever psychology the simulation has is left implicit in the language model.
We review the literature on modeling human personalities with LLMs and find that, although personality, dark traits, cognitive ability, psychopathology, memory, drives and emotion have each been studied, no existing work integrates them into one model of a person.
We then propose such a model, the \emph{parametric human}.
A persona is a vector of stable traits (the six HEXACO domains, the Dark Tetrad, general cognitive ability and disintegration, a trait of psychosis proneness), sampled from a population correlation structure, together with a state (homeostatic drives, core affect, memory and the state level of disintegration) that evolves in simulated time.
A control layer updates the state with explicit equations taken from psychology and compiles it, at every step, into the conditioning of the language model through text, activation steering and decoding parameters, while a gate based on item response theory is designed to make the persona's cognitive performance follow that of a human of the same ability.
We also propose a protocol to validate the realism of the resulting personas.

\end{abstract}

\section{Introduction}\label{sec:intro}

Today, LLMs are used as \say{silicon samples} that replace survey respondents \citep{Out_of_One_Many,Simulate_Multiple_Humans_Turing_Experiments}, as believable inhabitants of interactive worlds \citep{Generative_Agents_Interactive_Simulacra}, as digital twins of real individuals \citep{Generative_Agent_Simulations_1000_People}, as standardized patients for training therapists \citep{PATIENT_Psi_Simulate_Patients}, and as agents in simulations of whole societies \citep{AgentSociety_Large_Scale_Simulation}.
In most of these works, a person is defined by a short text in the prompt (a name, an age, an occupation, and/or a few adjectives), and the rest is left to the language model.
This works surprisingly well for some purposes, but it has well-documented limitations.
Simulated people are less varied than real people and tend to caricature the groups they represent \citep{CoMPosT_Caricature_LLM_Simulations,Misportray_and_Flatten_Identity_Groups,Digital_Twins_Funhouse_Mirrors}.
Their answers to personality questionnaires are distorted by social desirability \citep{Social_Desirability_Biases_Big_Five}, and they reason far better than the average human they are supposed to represent \citep{Digital_Twins_Funhouse_Mirrors}.
On top of that, they have no living, biological body (meaning that they are never hungry, tired or aroused) \citep{Embodiment_as_Mirage}, they do not perceive the passage of time between two calls, and their psychology most resembles that of WEIRD (Western, Educated, Industrialized, Rich and Democratic) societies \citep{Which_Humans}.

Personality psychology, on the other hand, has spent a century building quantitative models of how people differ from one another.
There are well-validated models of broad personality traits \citep{HEXACO_Advantages}, of socially aversive traits \citep{The_Dark_Triad_of_Personality,Behavioral_Confirmation_of_Everyday_Sadism}, of cognitive ability \citep{CHC_Theory_and_the_Human_Cognitive_Abilities_Project}, of the personality organization that predisposes to psychosis \citep{Disintegration_A_Reconceptualization}, and of memory \citep{Episodic_and_Semantic_Memory}, emotion \citep{A_Circumplex_Model_of_Affect} and motivation \citep{Self-Determination_Theory}.
When these models are used with LLMs, it is mainly to administer questionnaires to the language model itself \citep{Humanity_Conversational_AI_PsychoBench,Psychometric_Framework_Personality_LLMs}, or to simulate people with one model at a time (e.g. the Big Five \citep{PersonaLLM_Express_Personality}, the Dark Triad \citep{Dark_Triad_Model_Organisms} or cognitive ability \citep{Downplay_Cognitive_Abilities_Persona}).

In this context, we review the literature and find that no existing model integrates these dimensions in a single simulated person (Section~\ref{sec:sota}), and we propose such a model (Section~\ref{sec:model}).
Its main idea is a division of labor.
The language model is excellent at what is hard to formalize (e.g. understanding a situation, generating the options it offers, and writing what a person would say or do), and it is poor at what psychology has already formalized (e.g. accumulating needs over time, trading them off in a calibrated way, failing at a task with the right probability, forgetting, and keeping a consistent and varied population).
We therefore put a \emph{control layer} between the world and the language model.
By \emph{world} we mean everything outside the simulated person that it perceives and acts upon (e.g. a simulated town and its other inhabitants, a survey, or a human who converses with it).
The control layer keeps an explicit state of the person, updates it with equations taken from psychology, and compiles it into the conditioning of the language model at every step.

The hypothesis of this work is that keeping the state of the person outside the language model, defined and updated by validated psychological models, serves the aim of simulating a realistic human being better than leaving that state for the language model to infer.
We must highlight that this work is theoretical.
That is to say, we argue for this hypothesis (Subsection~\ref{subsec:prelim}) and we turn it into testable predictions (Subsection~\ref{subsec:validation}), but we do not test it empirically here.
We build the model incrementally, from a static personality profile to the complete agent, and we illustrate it with two personas, Ana and Bruno.\footnote{This is a condensed version of the work. An extended version, with a worked example for every step of the model, is in preparation.}

\section{Related Work}\label{sec:sota}

\subsection{Personality in LLMs}

The first line of work treats the language model itself as a subject and administers personality questionnaires to it \citep{Who_is_GPT3_Personality_Values,Humanity_Conversational_AI_PsychoBench}.
The most thorough psychometric study established that the Big Five scores of large instruction-tuned models can be reliable and valid, and that the traits can be shaped through prompting \citep{Psychometric_Framework_Personality_LLMs}.
Beyond prompting, traits have been induced by fine-tuning \citep{BIG5_CHAT_Shaping_Personalities}, by model editing \citep{Editing_Personality_LLMs}, and by activation steering \citep{Activation_Space_Personality_Steering,Persona_Vectors_Monitoring}.
HEXACO has received much less attention than the Big Five \citep{Applying_Psychometrics_HEXACO_Generative_Agents}.
Dark Triad personas have been induced by narrow fine-tuning \citep{Dark_Triad_Model_Organisms} and by steering \citep{Exploitation_Without_Deception}, but prompting struggles to elicit high psychopathy \citep{TRAIT_Distinct_Consistent_Personality}, and we found no work on sadism, and therefore none on the Dark Tetrad.
This line of work has also produced important critiques, since LLM answers to personality tests show acquiescence and do not reproduce the factor structure of human tests \citep{Challenging_Validity_Personality_Tests}, and shift towards socially desirable answers \citep{Social_Desirability_Biases_Big_Five}.
The lesson for us is that a questionnaire score is not, by itself, evidence that a persona has a trait.

\subsection{Simulated People and Agents}

LLMs conditioned on demographic backstories reproduce the opinions of human subgroups \citep{Out_of_One_Many} and replicate classical experiments \citep{Simulate_Multiple_Humans_Turing_Experiments}, and digital twins built from two-hour interviews reproduce the survey answers of 1,052 people about 85\% as well as those people reproduce themselves \citep{Generative_Agent_Simulations_1000_People}.
Generative agents \citep{Generative_Agents_Interactive_Simulacra} introduced a memory stream retrieved by recency, importance and relevance, and later work organized long-term memory in several ways \citep{MemGPT_Towards_LLMs,MemoryBank_Enhancing_LLMs,Cognitive_Architectures_Language_Agents}, but none of these memory systems depends on the personality of the agent.
Bodily needs entered LLM agents with Humanoid Agents \citep{Humanoid_Agents_Platform}, D2A \citep{Simulating_Human_like_Daily_Activities} and AgentSociety \citep{AgentSociety_Large_Scale_Simulation}, although their needs are not modulated by traits nor taken from models of human physiology.
Simulating a person of a given ability is less studied \citep{Downplay_Cognitive_Abilities_Persona,Embracing_Imperfection_Simulating_Students}, and psychopathology has been simulated mainly for clinical training \citep{PATIENT_Psi_Simulate_Patients}.
Before LLMs, integrated agents such as PMFserv \citep{Human_Behavior_Models_PMFserv}, MicroPsi \citep{Principles_of_Synthetic_Intelligence} and ALMA \citep{ALMA_Layered_Model_of_Affect} had a rich control layer but a poor generative layer, and our model can be seen as a way of giving such a control layer a language model as its generator.
Among the most recent works, PersMem \citep{PersMem_Internalizing_Personality} ties traits to memory, \cite{Benchmarking_Psychological_Dynamics} sample Big Five traits from a multivariate normal distribution, and SPIN \citep{Enhancing_LLMs_with_Cognitive_Affective_Personality_Inference} infers states from traits, although with the language model and not with explicit equations.

\subsection{How Much Has Been Integrated}\label{subsec:gap}

Table~\ref{tab:gap} summarizes which dimensions are covered by the works closest to an integrated model.
None of them includes dark traits, cognitive ability or schizotypy together with drives and memory, and none derives the dynamics of its drives from models of human physiology nor makes them depend on the traits.
To the best of our knowledge, therefore, there is no existing model that integrates these dimensions.

\begin{table}[t]
    \centering\small
    \begin{tabular}{@{}lcccccccc@{}}
    \toprule
    Work & Tr & Dk & IQ & Sz & Mem & Dr & Em & Pop\\
    \midrule
    Generative agents \citep{Generative_Agents_Interactive_Simulacra} & & & & & $\bullet$ & & $\circ$ & \\
    Humanoid agents \citep{Humanoid_Agents_Platform} & & & & & $\bullet$ & $\bullet$ & $\bullet$ & \\
    D2A \citep{Simulating_Human_like_Daily_Activities} & & & & & $\circ$ & $\bullet$ & & \\
    AgentSociety \citep{AgentSociety_Large_Scale_Simulation} & $\circ$ & & & & $\bullet$ & $\bullet$ & $\bullet$ & $\circ$\\
    Human Simulacra \citep{Human_Simulacra_Personification} & $\bullet$ B5 & & & & $\bullet$ & & $\bullet$ & \\
    \cite{Humanoid_Artificial_Consciousness} & $\bullet$ MBTI & & & & $\bullet$ & $\bullet$ & $\bullet$ & \\
    PersMem \citep{PersMem_Internalizing_Personality} & $\bullet$ B5 & & & & $\bullet$ & & $\bullet$ & \\
    SPIN \citep{Enhancing_LLMs_with_Cognitive_Affective_Personality_Inference} & $\bullet$ & & & & & & $\circ$ & \\
    \cite{Benchmarking_Psychological_Dynamics} & $\circ$ B5 & & & & & & & $\bullet$\\
    \cite{Applying_Psychometrics_HEXACO_Generative_Agents} & $\bullet$ HEX & & & & & & & $\circ$\\
    \cite{Dark_Triad_Model_Organisms} & & $\bullet$ & & & & & & \\
    \cite{Downplay_Cognitive_Abilities_Persona} & & & $\circ$ & & & & & \\
    Patient-$\Psi$ \citep{PATIENT_Psi_Simulate_Patients} & & & & $\bullet$ & $\circ$ & & $\bullet$ & \\
    PMFserv \citep{Human_Behavior_Models_PMFserv} (no LLM) & $\bullet$ & & & & $\circ$ & $\bullet$ & $\bullet$ & \\
    \midrule
    This work & $\bullet$ HEX & $\bullet$ & $\bullet$ & $\bullet$ & $\bullet$ & $\bullet$ & $\bullet$ & $\bullet$\\
    \bottomrule
    \end{tabular}

    \caption{Dimensions covered by the works closest to an integrated model of a person ($\bullet$: modeled; $\circ$: partially, or only measured, not modeled).
    Tr: broad traits; Dk: dark traits; IQ: cognitive ability; Sz: schizotypy or other psychopathology; Mem: memory architecture; Dr: bodily drives; Em: emotion; Pop: personas sampled from a population correlation structure.}
    \label{tab:gap}
\end{table}

\section{The Parametric Human}\label{sec:model}

We build the model incrementally, in the same way as a neural network is usually presented, from a single neuron to a full network.
We start with a static personality profile (\caseref{1}), and we add, one at a time, dark traits and the structure of a population (\caseref{2}), cognitive ability (\caseref{3}), disintegration (\caseref{4}), memory (\caseref{5}), drives and incentives (\caseref{6}) and affect (\caseref{7}).
We must highlight that this decomposition is an abstraction, since in a real person these components do not work separately but as a whole (see Section~\ref{sec:beyond}).

\subsection{Preliminaries}\label{subsec:prelim}

A \emph{language model} $\mathcal{L}$ is a conditional distribution over sequences of tokens.
Given a context $c$, it samples a continuation $u \sim \mathcal{L}(\cdot \mid c)$, which is whatever the simulated person does at a given step (e.g. an utterance, an answer to a test item, or the description of an action).

\begin{definition}[Persona]\label{def:persona}
A \emph{persona} is a pair $P = (\theta, s_0)$, where $\theta$ is a vector of stable parameters (traits, abilities and individual constants) and $s_0$ is an initial state.
The \emph{state} at step $t$ is a tuple $s_t = (x_t, \alpha_t, \mathcal{M}_t, \delta_t, \varphi_t)$, where $x_t \in [0,1]^n$ are the deficits of the $n$ drives (\caseref{6}), $\alpha_t = (v_t, a_t)$ is the core affect, valence and arousal (\caseref{7}), $\mathcal{M}_t$ is the content of memory (\caseref{5}), $\delta_t$ is the state level of disintegration (\caseref{4}), and $\varphi_t$ are the momentary expressions of the traits (Subsection~\ref{subsec:integration}).
\end{definition}

\begin{definition}[Persona compiler and policy]\label{def:compiler}
A \emph{compiler} is a function $\mathcal{C}$ that maps the persona, its state and the current observation $o_t$ to a conditioning of the language model.
The \emph{policy} of the persona is
\begin{equation}\label{eq:policy}
\pi_P(u \mid s_t, o_t) \;=\; \Gamma\big(\mathcal{L}(\cdot \mid \mathcal{C}(\theta, s_t, o_t))\big),
\end{equation}
where $\Gamma$ is a (possibly empty) set of \emph{gates}, i.e. post-hoc filters that accept, reject or rewrite a sampled continuation (\caseref{3}).
After the action, the state is updated by a transition function $s_{t+1} = F(\theta, s_t, o_t, u_t, \Delta t)$, where $\Delta t$ is the simulated time that elapsed.
\end{definition}

\begin{figure}[t]
    \centering
    \begin{tikzpicture}[
      box/.style={draw, rounded corners=2pt, align=center, font=\small, minimum height=0.9cm, inner sep=4pt},
      st/.style={box, fill=blue!6, text width=2.5cm},
      ctl/.style={box, fill=orange!10, text width=2.6cm},
      lm/.style={box, fill=green!10, text width=2.4cm, minimum height=1.4cm},
      >=Stealth]
      \node[st] (traits) at (0,3.75) {Traits $\theta$\\ \scriptsize HEXACO, dark, $g$, $\Delta$, \dots};
      \node[st] (drives) at (0,2.35) {Drives $x_t$\\ \scriptsize hunger, sleep, \dots};
      \node[st] (affect) at (0,1.0) {Affect $\alpha_t$\\ \scriptsize valence, arousal};
      \node[st] (dis) at (0,-0.3) {Disintegration $\delta_t$};
      \node[st] (mem) at (0,-1.65) {Memory $\mathcal{M}_t$\\ \scriptsize episodic, semantic};
      \node[ctl] (appr) at (-4.2,1.0) {Appraisal\\ and perception};
      \node[box, text width=1.7cm] (world) at (-4.2,3.4) {World\\ $o_t$};
      \node[ctl] (comp) at (4.0,1.4) {Compiler $\mathcal{C}$\\ \scriptsize text, steering, decoding};
      \node[lm] (llm) at (4.0,-0.6) {Language\\ model $\mathcal{L}$};
      \node[ctl] (gate) at (4.0,-2.5) {Gates $\Gamma$\\ \scriptsize ability, consistency};
      \node[box, text width=1.7cm] (act) at (-4.2,-2.5) {Action $u_t$};
      \draw[->] (world) -- (appr);
      \draw[->] (appr) -- (affect);
      \draw[->] (appr.east) -- ++(0.5,0) |- (drives.west);
      \draw[->] (appr.east) -- ++(0.5,0) |- (mem.west);
      \draw[->] (appr.east) -- ++(0.5,0) |- (dis.west);
      \draw[->] (traits.east) -- ++(0.6,0) |- (comp.west);
      \draw[->] (drives.east) -- ++(0.6,0);
      \draw[->] (affect.east) -- ++(0.6,0);
      \draw[->] (dis.east) -- ++(0.6,0);
      \draw[->] (mem.east) -- ++(0.6,0) |- (comp.west);
      \draw[->] (comp) -- (llm);
      \draw[->] (llm) -- (gate);
      \draw[->] (gate) -- (act);
      \draw[->, dashed] (act) -- node[left, font=\scriptsize]{feedback} (appr);
    \end{tikzpicture}

    \caption{Architecture of a parametric persona. The state (blue) is updated by explicit equations (orange), and compiled into the conditioning of the language model (green), whose output passes through gates before becoming the action of the persona. Every arrow on the left is a function of the traits $\theta$.}
    \label{fig:architecture}
\end{figure}
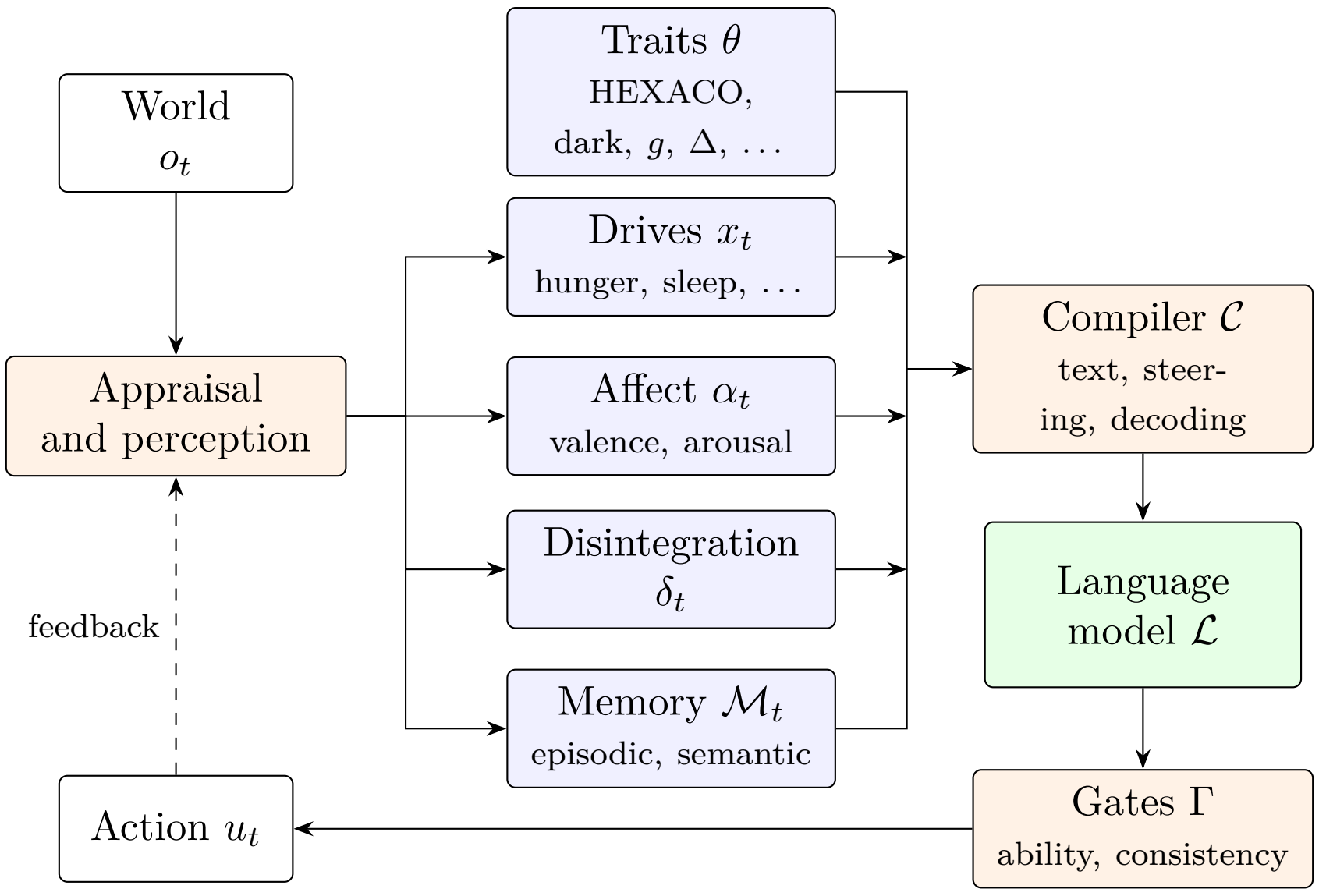

The transition function $F$ is the collection of the update rules that the following cases define.
The form of each rule is taken from an established psychological model.
Some of its constants are estimates from human data, and the rest are plausible values to be calibrated with the protocol of Subsection~\ref{subsec:validation}.
The conditioning produced by $\mathcal{C}$ can use up to three \emph{channels}, namely (i) the \emph{text channel} (e.g. a persona card, a state block, or retrieved memories), (ii) the \emph{representation channel}, i.e. vectors added to the hidden activations of $\mathcal{L}$, which is possible only for open-weight models \citep{Steering_Llama_2_Contrastive_Activation_Addition,Persona_Vectors_Monitoring}, and (iii) the \emph{decoding channel} (e.g. the temperature).
Figure~\ref{fig:architecture} shows the whole architecture.

The reader may wonder why the state is not simply left to the language model (e.g. by writing \say{you are hungry} in the prompt).
There are three reasons, which are the motivation of the whole design.
First, LLMs have no notion of time passing between calls, so a quantity that accumulates (e.g. hunger, sleep pressure or forgetting) must be integrated by someone else.
Second, the response of an LLM to a description is not calibrated.
For instance, \say{you are tired} may produce anything from a slight change of style to a theatrical yawn in every sentence, which is the caricature problem reported by \cite{CoMPosT_Caricature_LLM_Simulations}.
An explicit state allows to dose each influence, and the gates allow to enforce it.
Third, the explicit state can be inspected, logged and validated against psychological data.

Throughout this paper, $\mathrm{clip}_{[l,u]}(x) = \min(\max(x, l), u)$ is $x$ limited to the interval $[l,u]$, $\mathrm{round}(x)$ is the integer closest to $x$, $\mathrm{sig}(x) = 1/(1 + e^{-x})$ is the logistic function and $\mathrm{logit}$ its inverse, $\Phi$ and $\phi$ are the distribution function and the density of the standard normal distribution, and $\cos(q, e)$ is the cosine similarity of two vectors.

\subsection{Case 1: A Static Personality Profile}\label{subsec:case1}

We use the HEXACO model \citep{HEXACO_Advantages,Psychometric_Properties_of_the_HEXACO_100}, which describes personality with six domains, namely Honesty-Humility (H), Emotionality (E), eXtraversion (X), Agreeableness (A), Conscientiousness (C) and Openness to Experience (O), with 25 facets in total.
We prefer it over the Big Five because Honesty-Humility captures a large part of the variance of the dark traits (\caseref{2}), and little is lost with respect to the Big Five \citep{HEXACO_Advantages}.
A \emph{trait vector} is a vector $z \in \R^d$ of standardized scores with respect to a reference population ($d=6$ at the domain level, or $25$ at the facet level).

The text channel cannot transmit a real number with any reliability (i.e. an LLM does not behave very differently when told that its Agreeableness is $0.8$ or $0.9$ standard deviations above the mean), but it can use verbal descriptions at a small number of levels.

\begin{definition}[$K$-level rendering]\label{def:rendering}
Let $\tau_k = \Phi^{-1}(k/K)$ for $k = 1, \dots, K-1$, with $\tau_0 = -\infty$ and $\tau_K = +\infty$.
The \emph{level} of a z-score $z$ is $q_K(z) = \#\{k : z > \tau_k\} \in \{0, \dots, K-1\}$.
A \emph{$K$-level rendering} assigns to every trait $i$ and level $q$ a descriptor $\mathrm{desc}_i(q)$, i.e. a short sentence written from validated items of the questionnaire, and renders the trait vector as the list $\mathrm{desc}_i(q_K(z_i))$.
\end{definition}

The thresholds make the $K$ levels equiprobable, so a level carries $\log_2 K$ bits about the trait.
The loss of the rendering can also be quantified.

\begin{proposition}\label{prop:rendering}
Let $z \sim \mathcal{N}(0,1)$, and let $\hat z = m_{q_K(z)}$, where $m_q = \mathbb{E}[z \mid \tau_q < z \le \tau_{q+1}] = K\big(\phi(\tau_q) - \phi(\tau_{q+1})\big)$ is the best estimate of $z$ that a reader of the level can make.
Then the correlation between $z$ and $\hat z$ is $\rho_K = \big(\frac{1}{K}\sum_{q=0}^{K-1} m_q^2\big)^{1/2}$, and the mean squared error is $1 - \rho_K^2$.
\end{proposition}

\begin{proof}
Since $\hat z = \mathbb{E}[z \mid q_K(z)]$, the error $z - \hat z$ is uncorrelated with $\hat z$, so $\mathrm{Cov}(z,\hat z) = \mathbb{E}[\hat z^2] = \frac1K\sum_q m_q^2$ (each level has probability $1/K$), and $\mathbb{E}[(z-\hat z)^2] = 1 - \mathbb{E}[\hat z^2]$.
\end{proof}

For instance, a binary card (\say{high} or \say{low}) keeps a correlation of $0.798$ with the true trait, three levels keep $0.891$, five levels (as in a Likert item) keep $0.947$, and sixteen keep $0.989$.
In our first persona, Ana, a 34-year-old nurse with $(z_\mathrm{H}, z_\mathrm{E}, z_\mathrm{X}, z_\mathrm{A}, z_\mathrm{C}, z_\mathrm{O}) = (1.0, 0.6, 0.3, 0.8, 0.9, 0.5)$, the three-level card shows all domains as high except eXtraversion (since $\tau_2 = 0.431$), which is rendered as \say{sociable in familiar company}.

When the model is open, the continuous limit $K \to \infty$ is available through the representation channel.
Let $h^{(\ell)}$ be the residual-stream activation at layer $\ell$, and $v_i$ a \emph{trait direction}, obtained as the difference between the mean activations of the model when it produces text of high and of low trait $i$ \citep{Steering_Llama_2_Contrastive_Activation_Addition,Persona_Vectors_Monitoring}.
Then the steered model uses
\begin{equation}\label{eq:steer}
h^{(\ell)} \leftarrow h^{(\ell)} + \sum_{i=1}^{d} \lambda_i\, z_i\, v_i,
\end{equation}
where the gains $\lambda_i$ are calibrated so that the questionnaire score of the steered model grows by one standard deviation per unit of $z_i$.
The two channels are complementary, since the text says \emph{who} the person is in a way that the model can reason about, and steering sets the \emph{intensity}.

\subsection{Case 2: Dark Traits and the Structure of a Population}\label{subsec:case2}

The dark traits are socially aversive traits present, to different degrees, in the normal population.
These are Machiavellianism (Mach), narcissism (Narc), psychopathy (Psy) and sadism (Sad), which form the Dark Tetrad \citep{The_Dark_Triad_of_Personality,Behavioral_Confirmation_of_Everyday_Sadism,The_Short_Dark_Tetrad}.
Adding them to the trait vector raises a problem that was not visible before, since the traits are correlated.
The dark traits correlate strongly and negatively with Honesty-Humility, and positively with each other \citep{The_Dark_Core_of_Personality}.
A persona built by choosing each trait independently (e.g. \say{high Honesty-Humility and high Machiavellianism}) is therefore possible but rare, and a population of such personas does not resemble any human population.
The same applies to cognitive ability $g$ (\caseref{3}) and disintegration $\Delta$ (\caseref{4}), so we let $z = (z_\mathrm{H}, \dots, z_\mathrm{O}, z_\mathrm{Mach}, z_\mathrm{Narc}, z_\mathrm{Psy}, z_\mathrm{Sad}, g, \Delta) \in \R^{12}$.

\begin{definition}[Population model]\label{def:population}
The Gaussian population model is $z \sim \mathcal{N}(0, \Sigma)$, where $\Sigma$ is the correlation matrix of the traits in the reference population (see Table~\ref{tab:sigma}).
\end{definition}

\begin{table}[t]
    \centering\small
    \setlength{\tabcolsep}{5.5pt}
    \begin{tabular}{l|r*{11}{r}|}
     & H & E & X & A & C & O & Mach & Narc & Psy & Sad & $g$ & $\Delta$\\
    \hline
    H    & 1 & & & & & & & & & & & \\
    E    & .10 & 1 & & & & & & & & & & \\
    X    & 0 & $-$.15 & 1 & & & & & & & & & \\
    A    & .30 & 0 & .05 & 1 & & & & & & & & \\
    C    & .15 & 0 & .10 & .05 & 1 & & & & & & & \\
    O    & .10 & 0 & .10 & 0 & 0 & 1 & & & & & & \\
    Mach & $-$.57 & $-$.15 & $-$.05 & $-$.40 & $-$.20 & 0 & 1 & & & & & \\
    Narc & $-$.53 & $-$.05 & .45 & $-$.05 & 0 & .10 & .20 & 1 & & & & \\
    Psy  & $-$.70 & $-$.35 & .05 & $-$.40 & $-$.30 & 0 & .60 & .35 & 1 & & & \\
    Sad  & $-$.45 & $-$.20 & 0 & $-$.35 & $-$.15 & 0 & .45 & .25 & .55 & 1 & & \\
    $g$  & 0 & $-$.05 & 0 & 0 & 0 & .20 & 0 & 0 & $-$.10 & $-$.10 & 1 & \\
    $\Delta$ & $-$.15 & .24 & $-$.27 & $-$.19 & $-$.13 & 0 & .25 & .10 & .25 & .25 & $-$.15 & 1\\
    \hline
    \end{tabular}

    \caption{Correlation matrix $\Sigma$ used in the examples (lower triangle).
    The values follow \cite{Psychometric_Properties_of_the_HEXACO_100}, \cite{Psychopathy_Machiavellianism_and_Narcissism_in_HEXACO}, \cite{Towards_a_Personality_Model_Encompassing_Disintegration} and \cite{Personality_and_Intelligence_A_Meta_Analysis}, rounded.
    The correlations of sadism, and those of $\Delta$ and $g$ with the dark traits, are illustrative.
    The matrix is positive definite (smallest eigenvalue $0.151$).}
    \label{tab:sigma}
\end{table}

A user of the simulation rarely wants a random person, and most likely looks for a person with some specified characteristics (e.g. \say{a manipulative employee}) and a plausible completion of the rest.
The population model gives this completion directly.

\begin{proposition}[Coherent completion of a persona]\label{prop:conditional}
Let $z \sim \mathcal{N}(0,\Sigma)$ be split into specified traits $z_a$ and free traits $z_b$.
Given $z_a = a$,
\begin{equation}\label{eq:conditional}
z_b \mid z_a = a \;\sim\; \mathcal{N}\big(\Sigma_{ba}\Sigma_{aa}^{-1} a,\ \ \Sigma_{bb} - \Sigma_{ba}\Sigma_{aa}^{-1}\Sigma_{ab}\big).
\end{equation}
\end{proposition}

In simple terms, the conditional mean says what is typical of people like the one specified, and the conditional covariance says how much freedom is left.
For instance, our second persona, Bruno, is specified only by low Honesty-Humility ($z_\mathrm{H} = -1.5$), slightly below-average ability ($g = -0.4$) and high disintegration ($\Delta = 1.2$).
By \eqref{eq:conditional}, his conditional means are $z_\mathrm{A} = -0.59$, $z_\mathrm{Mach} = 1.01$, $z_\mathrm{Narc} = 0.81$, $z_\mathrm{Psy} = 1.21$ and $z_\mathrm{Sad} = 0.88$, with conditional standard deviations between $0.69$ and $0.98$.
That is to say, a typical member of this group is somewhat disagreeable and clearly elevated in all four dark traits, but a random draw may also give, for instance, a dishonest but agreeable and not at all callous individual, which is also a real kind of person.
For traits with skewed distributions (e.g. sadism), the same construction applies after a monotone transformation of each trait to normality (a Gaussian copula).

\subsection{Case 3: Cognitive Ability}\label{subsec:case3}

We represent general cognitive ability \citep{CHC_Theory_and_the_Human_Cognitive_Abilities_Project} with the z-score $g$, so that $\mathrm{IQ} = 100 + 15g$.
Cognitive ability raises a difficulty that personality does not.
A language model asked to play a person with an IQ of 85 either keeps its own (much higher) performance and only changes its style, or produces a caricature, with exaggerated errors and simplified language.
Neither is realistic.
People of average ability solve easy problems reliably, fail hard problems in characteristic ways, and their probability of success varies smoothly with difficulty, which is exactly what item response theory (IRT) describes \citep{Applications_of_Item_Response_Theory}.

\begin{definition}[Ability gate]\label{def:gate}
Let a task have a difficulty $b$ on the same scale as $g$, a discrimination $\nu > 0$, and a guessing probability $c \in [0,1)$.
The probability that a person with effective ability $\vartheta$ solves it is
\begin{equation}\label{eq:irt}
P(\text{correct} \mid \vartheta) = c + \frac{1-c}{1 + \exp\big(-1.7\,\nu\,(\vartheta - b)\big)}.
\end{equation}
The \emph{ability gate} samples $Y \sim \mathrm{Bernoulli}(P)$ (i.e. $Y = 1$ with probability $P$).
If $Y = 1$, the language model answers as the persona, with its full ability.
If $Y = 0$, it is asked for the \emph{most typical error} that a person would make on that task (e.g. the intuitive answer of a cognitive-reflection item).
\end{definition}

Ability is not constant within a person, because it is reduced by sleep deprivation \citep{A_Meta-Analysis_of_the_Impact_of_Short-Term_Sleep_Deprivation}, by hunger, by acute stress and, in an inverted-U fashion, by arousal that is too low or too high \citep{The_Relation_of_Strength_of_Stimulus}.

\begin{definition}[Effective ability]\label{def:effective}
The effective ability at step $t$ is
\begin{equation}\label{eq:effective}
\vartheta_t = g - w_s\, S^{\mathrm{eff}}_t - w_h\, x^{\mathrm{hunger}}_t - w_a\,(a_t - a^*)^2 - w_\delta \max(0, \delta_t),
\end{equation}
where $S^{\mathrm{eff}}_t$ is the sleep pressure and $x^{\mathrm{hunger}}_t$ the hunger deficit (\caseref{6}), $a_t$ the arousal and $a^*$ its optimal value (\caseref{7}), and $\delta_t$ the state disintegration (\caseref{4}).
We use $w_s = 0.8$, $w_h = 0.3$, $w_a = 0.6$, $a^* = 0.5$ and $w_\delta = 0.5$.
\end{definition}

For instance, the bat-and-ball item of the Cognitive Reflection Test \citep{Cognitive_Reflection_and_Decision_Making}, with $b = 0.5$, $\nu = 1$ and $c = 0$, is solved by about 30\% of the population, by Ana ($g = 0.67$) with probability $0.572$, and by Bruno with probability $0.178$.
No description in the prompt makes a strong model answer an item correctly with probability $0.178$, but the gate does.

The gate acts only when there is a task with a correct answer.
However, ability also shapes everything else a person says, so the compiler writes three resource limits in the state block.
The number of \emph{slots}, $\mathrm{slots}_t = \mathrm{clip}_{[2,7]}(4 + \mathrm{round}(\vartheta_t))$, represents working memory, of about four chunks for an average adult \citep{The_Magical_Number_4}, and is the number of retrieved memories placed in the context (\caseref{5}).
The number of reasoning \emph{steps}, $\mathrm{steps}_t = \mathrm{clip}_{[1,8]}(3 + \mathrm{round}(\vartheta_t + 0.5 z_\mathrm{C}))$, bounds the explicit inferences that an utterance may contain.
And the \emph{grade}, $\mathrm{grade}_t = \mathrm{clip}_{[3,16]}(\mathrm{round}(9 + 3\vartheta_t))$, is the target reading grade level of the persona's speech \citep{Derivation_of_New_Readability_Formulas}, since vocabulary is one of the subtests with the highest loading on general ability \citep{Wechsler_Adult_Intelligence_Scale_Fourth_Edition}.

\subsection{Case 4: Schizotypy and Disintegration}\label{subsec:case4}

Schizotypy is the personality organization that, in its extreme, predisposes to psychosis, but that in its milder forms is distributed in the general population \citep{Schizotypy_New_Dimensions}.
We adopt the disintegration model of \cite{Disintegration_A_Reconceptualization} as the trait $\Delta$.
What distinguishes people high in disintegration is not an odd style but systematic differences in \emph{processing}.
Namely, they assign salience to stimuli that others ignore \citep{Psychosis_as_a_State_of_Aberrant_Salience}, attribute hostile intentions to ambiguous events \citep{Suspicious_Minds}, have looser associations, and all of this gets worse under stress, as the diathesis-stress model predicts \citep{Schizophrenia_A_Neural_Diathesis-Stress_Model}.
We therefore implement each facet as an operator on the processing of the control layer.
For instance, perceptual distortions inject low-probability perceptual events into the observation, magical thinking weights co-occurrence as causation in memory, and executive impairment reduces effective ability \eqref{eq:effective}.

\begin{definition}[State disintegration]\label{def:state-dis}
The state disintegration at step $t$ is
\begin{equation}\label{eq:state-dis}
\delta_t = \Delta + \gamma\, \sigma_t\,(1 + \max(0,\Delta)) + \eta\, S^{\mathrm{eff}}_t,
\end{equation}
where $\sigma_t = \mathrm{clip}_{[0,1]}(2a_t\max(0,-v_t))$ is the current stress (high when affect is negative and aroused), $S^{\mathrm{eff}}_t$ is the sleep pressure, and $\gamma, \eta \ge 0$.
The factor $1 + \max(0,\Delta)$ implements the diathesis-stress interaction.
\end{definition}

\begin{definition}[Hostile attribution and associative temperature]\label{def:paranoia}
When an ambiguous social event has a base probability $p_0$ of being hostile, the persona attributes hostile intent with probability
\begin{equation}\label{eq:hostile}
p_{\mathrm{hostile}} = \mathrm{sig}\big(\mathrm{logit}(p_0) + k_\mathrm{par}\max(0, \delta_t) - k_\mathrm{A}\, z_\mathrm{A}\big),
\end{equation}
and associative retrieval (\caseref{5}) is perturbed with the temperature $T_t = T_0\exp\big(\lambda_T\max(0,\delta_t)\big)$.
We use $\gamma = 0.8$, $\eta = 0.5$, $k_\mathrm{par} = 1.2$, $k_\mathrm{A} = 0.4$, $T_0 = 1$ and $\lambda_T = 0.6$.
\end{definition}

For instance, when a neighbor coughs twice as they pass by ($p_0 = 0.15$), Ana reads it as hostile with probability $0.114$, and Bruno with probability $0.500$, which rises to $0.828$ after a stressful week with poor sleep.
What reaches the language model is not \say{be paranoid} but the result (i.e. \say{the neighbor coughed at you on purpose} appears in the state block as Bruno's interpretation of the event).
We stress that this case models a personality trait in the general population, not a diagnosis.

\subsection{Case 5: Memory}\label{subsec:case5}

Memory is selective, it fades, it is colored by mood, and it is reconstructed every time it is recalled \citep{The_Construction_of_Autobiographical_Memories}.
We keep the retrieval-augmented structure of LLM agents \citep{Generative_Agents_Interactive_Simulacra}, and make its parameters depend on the traits.
A memory record $m$ has a text, an encoding time $t_m$, an importance $\iota_m \in [0,1]$, an embedding $e_m$, and the valence $v_m$ and arousal $a_m$ of the affect at encoding.
Memory has an episodic store of events and a semantic store of beliefs written by reflection \citep{Episodic_and_Semantic_Memory}.

\begin{definition}[Retrieval score]\label{def:retrieval}
Given a cue with embedding $q$ and the current valence $v_t$, the score of record $m$ is
\begin{equation}\label{eq:retrieval}
\mathrm{Sc}(m) = w_r R(t - t_m, a_m) + w_\iota\, \iota_m + w_c \cos(q, e_m) + w_v (1 + 0.5 z_\mathrm{E})\, v_m v_t,
\end{equation}
with the retrievability $R(\Delta t, a) = (1 + \Delta t / \tau_m)^{-d_0 (1 - \kappa a)}$.
The persona retrieves the $\mathrm{slots}_t$ records (\caseref{3}) with the highest scores, perturbed by Gumbel noise of scale $T_t - T_0$ (\caseref{4}).
\end{definition}

The four terms have a psychological reading.
The first is forgetting, which follows a power law \citep{On_the_Form_of_Forgetting} and is slower for emotionally arousing events.
The second is the significance of the event for the person, the third is relevance to the present, and the fourth is mood-congruent recall \citep{Mood_and_Memory}, which is stronger in people high in Emotionality.
In this way, in a bad mood Ana recalls first the criticism of her supervisor and a patient who died, whereas in a good mood her mother's praise climbs to second place.
Additionally, \emph{reflection} summarizes episodes into beliefs, \emph{reconsolidation} rewrites a retrieved record in the direction of the current mood with a probability that grows with $\delta_t$, and a generated \emph{life history} gives the persona a past and a narrative identity \citep{Narrative_Identity}.

\subsection{Case 6: Drives and Incentives}\label{subsec:case6}

Real people act, to a large extent, to satisfy physiological and psychological needs \citep{Self-Determination_Theory}.
We model them with homeostatic deficits, following the drive-reduction tradition \citep{Principles_of_Behavior} in its modern reinforcement-learning form \citep{Homeostatic_Reinforcement_Learning}.

\begin{definition}[Homeostatic drives]\label{def:drives}
Each drive $j$ has a deficit $x_j \in [0,1]$, which grows at a rate $r_j$ and is reduced by the actions that satisfy it, $x_j \leftarrow \mathrm{clip}_{[0,1]}(x_j + r_j \Delta t - \Delta x_j(u))$.
The strength of the drive is $D_j(x_j) = w_j\, x_j^{p}$, with $p > 1$, so that it is negligible when the deficit is small and dominant when it is large.
\end{definition}

Sleep follows the two-process model \citep{A_Two_Process_Model_of_Sleep_Regulation}, where the homeostatic pressure $S$ rises during wakefulness as $S \leftarrow 1 - (1 - S)e^{-\Delta t/\tau_w}$ and decays during sleep as $S \leftarrow S e^{-\Delta t/\tau_s}$, with the time constants $\tau_w = 18.2$ h and $\tau_s = 4.2$ h fitted to human data \citep{Timing_of_Human_Sleep}.
A circadian process $C(h) = 0.12\cos(2\pi(h - 17)/24)$ opposes it, and the sleep deficit is $S^\mathrm{eff} = \mathrm{clip}_{[0,1]}(S - C)$.
Hunger, the social need (which grows faster for extraverts) and the sexual drive \citep{The_Revised_Sociosexual_Orientation_Inventory} follow the same pattern, with rates to be calibrated.

As in incentive-salience theory \citep{Parsing_Reward}, a need becomes a motive when the situation offers a way of satisfying it.
We let the language model propose candidate actions, and we score them in the control layer.

\begin{definition}[Action selection]\label{def:selection}
Each candidate action $u$ comes with predicted reductions $\Delta x_j(u)$, a delay $\ell(u)$ until they happen, and a value term $V(u)$ for its fit with the norms and values of the persona.
Its utility is
\begin{equation}\label{eq:utility}
U(u) = \frac{\sum_j D'_j(x_j)\, \Delta x_j(u)}{1 + k\,\ell(u)} + V(u),
\end{equation}
where $D'_j$ is the derivative of $D_j$, and the denominator is hyperbolic discounting \citep{Specious_Reward}.
The persona chooses $u$ with probability proportional to $\exp(\beta U(u))$, where $k = 0.5\exp(-0.5 z_\mathrm{C} + 0.4 z_\mathrm{Psy})$ and $\beta = 4\exp(0.3 z_\mathrm{C})$.
\end{definition}

The value term is where personality meets incentives.
For example, a norm violation costs $V = \min(0, -0.8(1 + z_\mathrm{H}) - 0.2 z_\mathrm{A})$, so it costs more to people high in Honesty-Humility and Agreeableness, and nothing to people low enough in them.
For instance, hungry at 12:30 with a report pending, Ana most likely (with probability $0.76$) finishes the report first, whereas Bruno most likely eats now, and about one time in eight takes his colleague's sandwich from the fridge.
Drives also modify the rest of the state.
For instance, hunger lowers the momentary Agreeableness (people get \say{hangry}) \citep{Feeling_Hangry}, and sleep pressure lowers effective ability and raises state disintegration.

\subsection{Case 7: Affect}\label{subsec:case7}

Every previous case refers to affect, and core affect has been described as the felt side of the regulation of the body \citep{Interoceptive_Inference_Emotion_and_the_Embodied_Self,Continuous_Organismic_Sentience}.
We use the two-dimensional core affect of \cite{A_Circumplex_Model_of_Affect}, valence $v \in [-1,1]$ and arousal $a \in [0,1]$, with an appraisal of events in the tradition of \cite{The_Cognitive_Structure_of_Emotions}.
We do not include the third dimension that is often added, dominance \citep{Pleasure_Arousal_Dominance_A_General_Framework}, because it is strongly correlated with valence \citep{Norms_of_Valence_Arousal_and_Dominance}, and the distinction it carries (e.g. anger versus fear) is already made by the appraisal of agency.

\begin{definition}[Core affect dynamics]\label{def:affect}
Between events, affect relaxes exponentially towards its baseline, $v \leftarrow v_0 + (v - v_0)e^{-\mu\Delta t}$ and $a \leftarrow a_0 + (a - a_0)e^{-\mu\Delta t}$, with $v_0 = 0.25 z_\mathrm{X} - 0.2 z_\mathrm{E} - 0.15\Delta$, $a_0 = 0.5 + 0.1 z_\mathrm{X} + 0.1 z_\mathrm{E}$ and $\mu = 0.5$ per hour.
An event with goal congruence $\gamma_e \in [-1,1]$ (estimated by the language model) adds an impulse.
For a negative event, $\Delta v = 0.4\gamma_e (1 + 0.3 z_\mathrm{E} - 0.3 z_\mathrm{Psy})$ and $\Delta a = 0.3|\gamma_e|(1 + 0.3 z_\mathrm{E})$, and for a positive one, $\Delta v = 0.4\gamma_e(1 + 0.2 z_\mathrm{X})$ and $\Delta a = 0.2\gamma_e$.
A negative event caused by another person is labeled \emph{anger} if $z_\mathrm{A} < 0$ or $z_\mathrm{Narc} > 0.5$, and \emph{distress} otherwise, and one caused by circumstances is labeled \emph{fear} if $z_\mathrm{E} > 0.5$, and \emph{distress} otherwise.
\end{definition}

For instance, when a colleague presents her work as their own, Ana feels distress, while Bruno, whose psychopathy dampens the impulse, nevertheless feels anger, which combined with his paranoia will color his interpretation of the next ambiguous event.

\subsection{The Complete Model}\label{subsec:integration}

One more component is needed.
Whole trait theory \citep{Whole_Trait_Theory} shows that a person's momentary behavior varies around their trait level almost as much as people vary between them.
We therefore let the momentary trait expression be
\begin{equation}\label{eq:state-trait}
\varphi_{t,i} = z_i + \sum_k \beta_{ik}\, c_{t,k} + \epsilon_{t,i}, \qquad \epsilon_{t,i} \sim \mathcal{N}(0, \omega_i^2),
\end{equation}
where $c_t$ are features of the situation (e.g. being with friends, or being hungry), $\beta_{ik}$ their effects \citep{A_Cognitive-Affective_System_Theory_of_Personality}, and $\omega_i$ is the person's variability.
Further dimensions (e.g. values, attachment, demographics, social relationships or health) enter the model with the same mechanisms, as a trait in $z$, a term in $V$, a gain, or text in the persona card.

Algorithm~\ref{alg:step} puts all the cases together into one step of the simulation.
It has one call to the language model to appraise the observation and propose actions, one to write the action, and possibly one more if the ability gate rejects an answer.
For instance, at 12:30 on a Tuesday, three hours after the incident with her colleague, the compiler writes the following state block for Ana:
\begin{quote}\small\ttfamily\raggedright
Time: Tuesday 12:30.\\
Body: very hungry, a little sleepy, a little lonely.\\
Mood: neutral (valence -0.06, arousal 0.65); current emotion: distress.\\
You can keep about 4 things in mind and think at most 4 steps ahead;\\ speak at a level of about grade 9.\\
Right now you are less patient than usual (you are hungry).\\
What comes to mind:\\
\hspace*{1em}* Supervisor criticized report\\
\hspace*{1em}* Patient died on night shift\\
\hspace*{1em}* Mother's praise at graduation\\
\hspace*{1em}* Lunch with Bea last Tuesday\\
Chosen action: finish the report, then eat.
\end{quote}
When a colleague asks her to come to lunch, the language model now has everything it needs to write a reply that is Ana's, on that day, at that hour.

\begin{algorithm}[t]
    \caption{One step of a parametric persona.}
    \label{alg:step}

    \begin{algorithmic}[1]
    \Require persona $(\theta, s_t)$, observation $o_t$, elapsed time $\Delta t$
    \State update drives, sleep pressure and affect relaxation over $\Delta t$ \Comment{\caseref{6}, \caseref{7}}
    \State $(\gamma_e, \text{agency}, \text{ambiguity}, \text{cue}) \gets \mathcal{L}(\text{appraisal prompt}(o_t))$ \Comment{appraisal}
    \State apply hostile attribution \eqref{eq:hostile} and perceptual operators to $o_t$ \Comment{\caseref{4}}
    \State update affect with the appraisal impulse; update $\sigma_t$ and $\delta_t$ \eqref{eq:state-dis} \Comment{\caseref{4}, \caseref{7}}
    \State encode $o_t$ as a memory record if its importance passes the threshold \Comment{\caseref{5}}
    \State compute $\vartheta_t$ \eqref{eq:effective}, $\mathrm{slots}_t$, $\mathrm{steps}_t$, $\mathrm{grade}_t$; sample $\varphi_t$ \eqref{eq:state-trait} \Comment{\caseref{3}}
    \State retrieve the top $\mathrm{slots}_t$ memories by \eqref{eq:retrieval} at temperature $T_t$ \Comment{\caseref{5}}
    \State candidates $\gets \mathcal{L}(\text{options prompt})$; choose $u$ by \eqref{eq:utility} \Comment{\caseref{6}}
    \State $c \gets \mathcal{C}(\theta, s_t, o_t, u)$: persona card, state block, chosen action; steering \eqref{eq:steer}
    \State $u_t \gets \mathcal{L}(\cdot \mid c)$; if $o_t$ poses a task, apply the ability gate \eqref{eq:irt} \Comment{\caseref{3}}
    \State apply consistency gate; reduce deficits by $\Delta x(u_t)$; store $u_t$ in memory
    \State \Return $u_t$, $s_{t+1}$
    \end{algorithmic}
\end{algorithm}

\subsection{Validation}\label{subsec:validation}

A simulated person is realistic only to the extent that it has been shown to be so.
We propose the following criteria, ordered from the easiest to the hardest to satisfy, each computed for a population of personas sampled from the population model.
\begin{enumerate}
\item \textbf{Trait fidelity.} The scores of the personas on validated questionnaires (HEXACO-100, SD4, DELTA, an ability test) should correlate with the target traits, with the discriminant pattern of a multitrait-multimethod matrix \citep{Convergent_and_Discriminant_Validation}.
\item \textbf{Structural fidelity.} The measured scores should reproduce $\Sigma$ and the factor structure of the questionnaires \citep{Tuckers_Congruence_Coefficient}, which detects the collapse onto social desirability \citep{Social_Desirability_Biases_Big_Five}.
\item \textbf{Behavioral validity.} The personas should reproduce known relations between traits and behavior, with similar effect sizes (e.g. Honesty-Humility and fairness in the dictator game \citep{Pillars_of_Cooperation}).
\item \textbf{Ability calibration.} The proportion of correct answers, as a function of $g$, should follow the item characteristic curves estimated in humans.
\item \textbf{Temporal coherence.} Trait scores should be stable over simulated weeks while momentary states vary as in \eqref{eq:state-trait}.
\item \textbf{Ecological realism.} The daily activities of the personas should resemble time-use data.
\item \textbf{Indistinguishability.} Judges should not tell personas from humans with the same traits better than chance, and the variance among personas should match the human variance \citep{CoMPosT_Caricature_LLM_Simulations}.
\end{enumerate}
These criteria also define the calibration procedure, where the free constants of the model are fitted on one set of personas and tasks, and evaluated on another.

\section{Ethical Considerations}\label{sec:ethics}

A model that makes simulated people more realistic also makes them more useful for harmful purposes.
Dark personas can be used to manipulate real people at scale, so we recommend that they interact only with other simulated agents or with informed participants, noting that inducing dark traits in a model can generalize beyond the intended scope \citep{Dark_Triad_Model_Organisms}.
Simulations of clinical conditions must be designed and validated with clinicians, and personas with low cognitive ability must not become caricatures nor be tied to demographic groups.
Digital twins of real individuals require their informed consent, and simulated people must be identified as such whenever they interact with humans.
Finally, a realistic simulation is not a substitute for human participants, and conclusions about humans must be confirmed with humans.

\section{What the Map Leaves Out}\label{sec:beyond}

What this paper offers is a psychologically grounded methodology for modeling human beings with language models, not a theory of what a human being \emph{is}.
That is to say, the map is not the territory \citep{Science_and_Sanity}.
In the terms of Dilthey's distinction between \emph{explaining} and \emph{understanding} \citep{Descriptive_Psychology_and_Historical_Understanding}, the model can explain from the outside why Ana finishes the report before eating, while the answer that Ana herself would give, from her lived experience, is left to the language model.
Similarly, what \caseref{6} supplies is the body as an object (\emph{K\"orper}), and not the lived body (\emph{Leib}) \citep{Ideas_Pertaining_to_a_Pure_Phenomenology_Second_Book,Phenomenology_of_Perception}, so whatever bodily experience reaches the simulation reaches it as text about bodies \citep{Embodiment_as_Mirage}.
Finally, from an enactive perspective, meaning is generated \emph{in} the interaction \citep{Participatory_Sense_Making,Intercorporeality_and_Interaffectivity}, whereas our model is individualist by construction.
A relation represented as a variable in the state is still a relation seen from the outside, and the first-person experience of participating in it remains beyond the map.

\section{Conclusions}\label{sec:conclusions}

We found that, although each dimension of a person has been studied with LLMs, no existing work integrates them into one model.
We proposed such a model, the \emph{parametric human}, which is a vector of traits sampled from a population structure, a state that evolves in simulated time, and a control layer that updates the state with equations taken from psychology and compiles it into the conditioning of the language model.
As far as we know, several of its choices are new in this context, such as HEXACO together with the Dark Tetrad, cognitive ability and disintegration in one population model, an ability gate based on item response theory, disintegration as operators on processing, trait- and mood-dependent memory, and drives with physiological dynamics whose trade-offs depend on the traits.
The main limitation of this work is that the model has not yet been validated empirically.
The next step is to implement the complete loop with an open-weight model, calibrate its constants with the protocol of Subsection~\ref{subsec:validation}, and compare it with a baseline that describes the same persona in a prompt.

\bibliographystyle{apacite}
\bibliography{references}

\begin{thebibliography}{}

\bibitem [\protect \citeauthoryear {%
Aher%
, Arriaga%
\BCBL {}\ \BBA {} Kalai%
}{%
Aher%
\ \protect \BOthers {.}}{%
{\protect \APACyear {2023}}%
}]{%
Simulate_Multiple_Humans_Turing_Experiments}
\APACinsertmetastar {%
Simulate_Multiple_Humans_Turing_Experiments}%
\begin{APACrefauthors}%
Aher, G\BPBI V.%
, Arriaga, R\BPBI I.%
\BCBL {}\ \BBA {} Kalai, A\BPBI T.%
\end{APACrefauthors}%
\unskip\
\newblock
\APACrefYearMonthDay{2023}{}{}.
\newblock
{\BBOQ}\APACrefatitle {{Using Large Language Models to Simulate Multiple Humans
  and Replicate Human Subject Studies}} {{Using Large Language Models to
  Simulate Multiple Humans and Replicate Human Subject Studies}}.{\BBCQ}
\newblock
\BIn{} \APACrefbtitle {{Proceedings of the 40th International Conference on
  Machine Learning}} {{Proceedings of the 40th International Conference on
  Machine Learning}}\ (\BPG~337-371).
\PrintBackRefs{\CurrentBib}

\bibitem [\protect \citeauthoryear {%
Ainslie%
}{%
Ainslie%
}{%
{\protect \APACyear {1975}}%
}]{%
Specious_Reward}
\APACinsertmetastar {%
Specious_Reward}%
\begin{APACrefauthors}%
Ainslie, G.%
\end{APACrefauthors}%
\unskip\
\newblock
\APACrefYearMonthDay{1975}{}{}.
\newblock
{\BBOQ}\APACrefatitle {{Specious Reward: A Behavioral Theory of Impulsiveness
  and Impulse Control}} {{Specious Reward: A Behavioral Theory of Impulsiveness
  and Impulse Control}}.{\BBCQ}
\newblock
\APACjournalVolNumPages{{Psychological Bulletin}}{82}{4}{463-496}.
\PrintBackRefs{\CurrentBib}

\bibitem [\protect \citeauthoryear {%
Anglim%
\ \protect \BOthers {.}}{%
Anglim%
\ \protect \BOthers {.}}{%
{\protect \APACyear {2022}}%
}]{%
Personality_and_Intelligence_A_Meta_Analysis}
\APACinsertmetastar {%
Personality_and_Intelligence_A_Meta_Analysis}%
\begin{APACrefauthors}%
Anglim, J.%
, Dunlop, P\BPBI D.%
, Wee, S.%
, Horwood, S.%
, Wood, J\BPBI K.%
\BCBL {}\ \BBA {} Marty, A.%
\end{APACrefauthors}%
\unskip\
\newblock
\APACrefYearMonthDay{2022}{}{}.
\newblock
{\BBOQ}\APACrefatitle {{Personality and Intelligence: A Meta-Analysis}}
  {{Personality and Intelligence: A Meta-Analysis}}.{\BBCQ}
\newblock
\APACjournalVolNumPages{{Psychological Bulletin}}{148}{5-6}{301-336}.
\PrintBackRefs{\CurrentBib}

\bibitem [\protect \citeauthoryear {%
Argyle%
\ \protect \BOthers {.}}{%
Argyle%
\ \protect \BOthers {.}}{%
{\protect \APACyear {2023}}%
}]{%
Out_of_One_Many}
\APACinsertmetastar {%
Out_of_One_Many}%
\begin{APACrefauthors}%
Argyle, L\BPBI P.%
, Busby, E\BPBI C.%
, Fulda, N.%
, Gubler, J\BPBI R.%
, Rytting, C.%
\BCBL {}\ \BBA {} Wingate, D.%
\end{APACrefauthors}%
\unskip\
\newblock
\APACrefYearMonthDay{2023}{}{}.
\newblock
{\BBOQ}\APACrefatitle {{Out of One, Many: Using Language Models to Simulate
  Human Samples}} {{Out of One, Many: Using Language Models to Simulate Human
  Samples}}.{\BBCQ}
\newblock
\APACjournalVolNumPages{{Political Analysis}}{31}{3}{337-351}.
\PrintBackRefs{\CurrentBib}

\bibitem [\protect \citeauthoryear {%
Ashton%
\ \BBA {} Lee%
}{%
Ashton%
\ \BBA {} Lee%
}{%
{\protect \APACyear {2007}}%
}]{%
HEXACO_Advantages}
\APACinsertmetastar {%
HEXACO_Advantages}%
\begin{APACrefauthors}%
Ashton, M\BPBI C.%
\BCBT {}\ \BBA {} Lee, K.%
\end{APACrefauthors}%
\unskip\
\newblock
\APACrefYearMonthDay{2007}{}{}.
\newblock
{\BBOQ}\APACrefatitle {{Empirical, Theoretical, and Practical Advantages of the
  HEXACO Model of Personality Structure}} {{Empirical, Theoretical, and
  Practical Advantages of the HEXACO Model of Personality Structure}}.{\BBCQ}
\newblock
\APACjournalVolNumPages{{Personality and Social Psychology
  Review}}{11}{2}{150-166}.
\PrintBackRefs{\CurrentBib}

\bibitem [\protect \citeauthoryear {%
Atari%
, Xue%
, Park%
, Blasi%
\BCBL {}\ \BBA {} Henrich%
}{%
Atari%
\ \protect \BOthers {.}}{%
{\protect \APACyear {2023}}%
}]{%
Which_Humans}
\APACinsertmetastar {%
Which_Humans}%
\begin{APACrefauthors}%
Atari, M.%
, Xue, M\BPBI J.%
, Park, P\BPBI S.%
, Blasi, D\BPBI E.%
\BCBL {}\ \BBA {} Henrich, J.%
\end{APACrefauthors}%
\unskip\
\newblock
\APACrefYearMonthDay{2023}{}{}.
\newblock
\APACrefbtitle {{Which Humans?}} {{Which Humans?}}
\newblock
\APACrefnote{{PsyArXiv preprint}}
\PrintBackRefs{\CurrentBib}

\bibitem [\protect \citeauthoryear {%
Bach%
}{%
Bach%
}{%
{\protect \APACyear {2009}}%
}]{%
Principles_of_Synthetic_Intelligence}
\APACinsertmetastar {%
Principles_of_Synthetic_Intelligence}%
\begin{APACrefauthors}%
Bach, J.%
\end{APACrefauthors}%
\unskip\
\newblock
\APACrefYear{2009}.
\newblock
\APACrefbtitle {{Principles of Synthetic Intelligence PSI: An Architecture of
  Motivated Cognition}} {{Principles of Synthetic Intelligence PSI: An
  Architecture of Motivated Cognition}}.
\newblock
\APACaddressPublisher{}{{Oxford University Press}}.
\PrintBackRefs{\CurrentBib}

\bibitem [\protect \citeauthoryear {%
Berg%
\ \BBA {} Lulla%
}{%
Berg%
\ \BBA {} Lulla%
}{%
{\protect \APACyear {2026}}%
}]{%
Exploitation_Without_Deception}
\APACinsertmetastar {%
Exploitation_Without_Deception}%
\begin{APACrefauthors}%
Berg, C.%
\BCBT {}\ \BBA {} Lulla, R.%
\end{APACrefauthors}%
\unskip\
\newblock
\APACrefYearMonthDay{2026}{}{}.
\newblock
{\BBOQ}\APACrefatitle {{Exploitation Without Deception: Dark Triad Feature
  Steering Reveals Separable Antisocial Circuits in Language Models}}
  {{Exploitation Without Deception: Dark Triad Feature Steering Reveals
  Separable Antisocial Circuits in Language Models}}.{\BBCQ}
\newblock
\APACjournalVolNumPages{{ArXiv}}{2605.09773}{}{}.
\PrintBackRefs{\CurrentBib}

\bibitem [\protect \citeauthoryear {%
Berridge%
\ \BBA {} Robinson%
}{%
Berridge%
\ \BBA {} Robinson%
}{%
{\protect \APACyear {1998}}%
}]{%
Parsing_Reward}
\APACinsertmetastar {%
Parsing_Reward}%
\begin{APACrefauthors}%
Berridge, K\BPBI C.%
\BCBT {}\ \BBA {} Robinson, T\BPBI E.%
\end{APACrefauthors}%
\unskip\
\newblock
\APACrefYearMonthDay{1998}{}{}.
\newblock
{\BBOQ}\APACrefatitle {{What Is the Role of Dopamine in Reward: Hedonic Impact,
  Reward Learning, or Incentive Salience?}} {{What Is the Role of Dopamine in
  Reward: Hedonic Impact, Reward Learning, or Incentive Salience?}}{\BBCQ}
\newblock
\APACjournalVolNumPages{{Brain Research Reviews}}{28}{3}{309-369}.
\PrintBackRefs{\CurrentBib}

\bibitem [\protect \citeauthoryear {%
Bhandari%
\ \protect \BOthers {.}}{%
Bhandari%
\ \protect \BOthers {.}}{%
{\protect \APACyear {2026}}%
}]{%
Activation_Space_Personality_Steering}
\APACinsertmetastar {%
Activation_Space_Personality_Steering}%
\begin{APACrefauthors}%
Bhandari, P.%
, Fay, N.%
, Selvaganapathy, S.%
, Datta, A.%
, Naseem, U.%
\BCBL {}\ \BBA {} Nasim, M.%
\end{APACrefauthors}%
\unskip\
\newblock
\APACrefYearMonthDay{2026}{}{}.
\newblock
{\BBOQ}\APACrefatitle {{Activation-Space Personality Steering: Hybrid Layer
  Selection for Stable Trait Control in LLMs}} {{Activation-Space Personality
  Steering: Hybrid Layer Selection for Stable Trait Control in LLMs}}.{\BBCQ}
\newblock
\BIn{} \APACrefbtitle {{Proceedings of the 19th Conference of the European
  Chapter of the Association for Computational Linguistics}} {{Proceedings of
  the 19th Conference of the European Chapter of the Association for
  Computational Linguistics}}\ (\BPG~6388-6403).
\PrintBackRefs{\CurrentBib}

\bibitem [\protect \citeauthoryear {%
Borb{\'e}ly%
}{%
Borb{\'e}ly%
}{%
{\protect \APACyear {1982}}%
}]{%
A_Two_Process_Model_of_Sleep_Regulation}
\APACinsertmetastar {%
A_Two_Process_Model_of_Sleep_Regulation}%
\begin{APACrefauthors}%
Borb{\'e}ly, A\BPBI A.%
\end{APACrefauthors}%
\unskip\
\newblock
\APACrefYearMonthDay{1982}{}{}.
\newblock
{\BBOQ}\APACrefatitle {{A Two Process Model of Sleep Regulation}} {{A Two
  Process Model of Sleep Regulation}}.{\BBCQ}
\newblock
\APACjournalVolNumPages{{Human Neurobiology}}{1}{3}{195-204}.
\PrintBackRefs{\CurrentBib}

\bibitem [\protect \citeauthoryear {%
Bower%
}{%
Bower%
}{%
{\protect \APACyear {1981}}%
}]{%
Mood_and_Memory}
\APACinsertmetastar {%
Mood_and_Memory}%
\begin{APACrefauthors}%
Bower, G\BPBI H.%
\end{APACrefauthors}%
\unskip\
\newblock
\APACrefYearMonthDay{1981}{}{}.
\newblock
{\BBOQ}\APACrefatitle {{Mood and Memory}} {{Mood and Memory}}.{\BBCQ}
\newblock
\APACjournalVolNumPages{{American Psychologist}}{36}{2}{129-148}.
\PrintBackRefs{\CurrentBib}

\bibitem [\protect \citeauthoryear {%
Buckels%
, Jones%
\BCBL {}\ \BBA {} Paulhus%
}{%
Buckels%
\ \protect \BOthers {.}}{%
{\protect \APACyear {2013}}%
}]{%
Behavioral_Confirmation_of_Everyday_Sadism}
\APACinsertmetastar {%
Behavioral_Confirmation_of_Everyday_Sadism}%
\begin{APACrefauthors}%
Buckels, E\BPBI E.%
, Jones, D\BPBI N.%
\BCBL {}\ \BBA {} Paulhus, D\BPBI L.%
\end{APACrefauthors}%
\unskip\
\newblock
\APACrefYearMonthDay{2013}{}{}.
\newblock
{\BBOQ}\APACrefatitle {{Behavioral Confirmation of Everyday Sadism}}
  {{Behavioral Confirmation of Everyday Sadism}}.{\BBCQ}
\newblock
\APACjournalVolNumPages{{Psychological Science}}{24}{11}{2201-2209}.
\PrintBackRefs{\CurrentBib}

\bibitem [\protect \citeauthoryear {%
Campbell%
\ \BBA {} Fiske%
}{%
Campbell%
\ \BBA {} Fiske%
}{%
{\protect \APACyear {1959}}%
}]{%
Convergent_and_Discriminant_Validation}
\APACinsertmetastar {%
Convergent_and_Discriminant_Validation}%
\begin{APACrefauthors}%
Campbell, D\BPBI T.%
\BCBT {}\ \BBA {} Fiske, D\BPBI W.%
\end{APACrefauthors}%
\unskip\
\newblock
\APACrefYearMonthDay{1959}{}{}.
\newblock
{\BBOQ}\APACrefatitle {{Convergent and Discriminant Validation by the
  Multitrait-Multimethod Matrix}} {{Convergent and Discriminant Validation by
  the Multitrait-Multimethod Matrix}}.{\BBCQ}
\newblock
\APACjournalVolNumPages{{Psychological Bulletin}}{56}{2}{81-105}.
\PrintBackRefs{\CurrentBib}

\bibitem [\protect \citeauthoryear {%
Cea%
\ \BBA {} Mart{\'i}nez-Pern{\'i}a%
}{%
Cea%
\ \BBA {} Mart{\'i}nez-Pern{\'i}a%
}{%
{\protect \APACyear {2023}}%
}]{%
Continuous_Organismic_Sentience}
\APACinsertmetastar {%
Continuous_Organismic_Sentience}%
\begin{APACrefauthors}%
Cea, I.%
\BCBT {}\ \BBA {} Mart{\'i}nez-Pern{\'i}a, D.%
\end{APACrefauthors}%
\unskip\
\newblock
\APACrefYearMonthDay{2023}{}{}.
\newblock
{\BBOQ}\APACrefatitle {{Continuous Organismic Sentience as the Integration of
  Core Affect and Vitality}} {{Continuous Organismic Sentience as the
  Integration of Core Affect and Vitality}}.{\BBCQ}
\newblock
\APACjournalVolNumPages{{Journal of Consciousness Studies}}{30}{3-4}{7-33}.
\PrintBackRefs{\CurrentBib}

\bibitem [\protect \citeauthoryear {%
Chen%
, Arditi%
, Sleight%
, Evans%
\BCBL {}\ \BBA {} Lindsey%
}{%
Chen%
\ \protect \BOthers {.}}{%
{\protect \APACyear {2025}}%
}]{%
Persona_Vectors_Monitoring}
\APACinsertmetastar {%
Persona_Vectors_Monitoring}%
\begin{APACrefauthors}%
Chen, R.%
, Arditi, A.%
, Sleight, H.%
, Evans, O.%
\BCBL {}\ \BBA {} Lindsey, J.%
\end{APACrefauthors}%
\unskip\
\newblock
\APACrefYearMonthDay{2025}{}{}.
\newblock
{\BBOQ}\APACrefatitle {{Persona Vectors: Monitoring and Controlling Character
  Traits in Language Models}} {{Persona Vectors: Monitoring and Controlling
  Character Traits in Language Models}}.{\BBCQ}
\newblock
\APACjournalVolNumPages{{ArXiv}}{2507.21509}{}{}.
\PrintBackRefs{\CurrentBib}

\bibitem [\protect \citeauthoryear {%
Cheng%
, Piccardi%
\BCBL {}\ \BBA {} Yang%
}{%
Cheng%
\ \protect \BOthers {.}}{%
{\protect \APACyear {2023}}%
}]{%
CoMPosT_Caricature_LLM_Simulations}
\APACinsertmetastar {%
CoMPosT_Caricature_LLM_Simulations}%
\begin{APACrefauthors}%
Cheng, M.%
, Piccardi, T.%
\BCBL {}\ \BBA {} Yang, D.%
\end{APACrefauthors}%
\unskip\
\newblock
\APACrefYearMonthDay{2023}{}{}.
\newblock
{\BBOQ}\APACrefatitle {{CoMPosT: Characterizing and Evaluating Caricature in
  LLM Simulations}} {{CoMPosT: Characterizing and Evaluating Caricature in LLM
  Simulations}}.{\BBCQ}
\newblock
\BIn{} \APACrefbtitle {{Proceedings of the 2023 Conference on Empirical Methods
  in Natural Language Processing}} {{Proceedings of the 2023 Conference on
  Empirical Methods in Natural Language Processing}}\ (\BPG~10853-10875).
\PrintBackRefs{\CurrentBib}

\bibitem [\protect \citeauthoryear {%
Conway%
\ \BBA {} Pleydell-Pearce%
}{%
Conway%
\ \BBA {} Pleydell-Pearce%
}{%
{\protect \APACyear {2000}}%
}]{%
The_Construction_of_Autobiographical_Memories}
\APACinsertmetastar {%
The_Construction_of_Autobiographical_Memories}%
\begin{APACrefauthors}%
Conway, M\BPBI A.%
\BCBT {}\ \BBA {} Pleydell-Pearce, C\BPBI W.%
\end{APACrefauthors}%
\unskip\
\newblock
\APACrefYearMonthDay{2000}{}{}.
\newblock
{\BBOQ}\APACrefatitle {{The Construction of Autobiographical Memories in the
  Self-Memory System}} {{The Construction of Autobiographical Memories in the
  Self-Memory System}}.{\BBCQ}
\newblock
\APACjournalVolNumPages{{Psychological Review}}{107}{2}{261-288}.
\PrintBackRefs{\CurrentBib}

\bibitem [\protect \citeauthoryear {%
Cowan%
}{%
Cowan%
}{%
{\protect \APACyear {2001}}%
}]{%
The_Magical_Number_4}
\APACinsertmetastar {%
The_Magical_Number_4}%
\begin{APACrefauthors}%
Cowan, N.%
\end{APACrefauthors}%
\unskip\
\newblock
\APACrefYearMonthDay{2001}{}{}.
\newblock
{\BBOQ}\APACrefatitle {{The Magical Number 4 in Short-Term Memory: A
  Reconsideration of Mental Storage Capacity}} {{The Magical Number 4 in
  Short-Term Memory: A Reconsideration of Mental Storage Capacity}}.{\BBCQ}
\newblock
\APACjournalVolNumPages{{Behavioral and Brain Sciences}}{24}{1}{87-114}.
\PrintBackRefs{\CurrentBib}

\bibitem [\protect \citeauthoryear {%
Daan%
, Beersma%
\BCBL {}\ \BBA {} Borb{\'e}ly%
}{%
Daan%
\ \protect \BOthers {.}}{%
{\protect \APACyear {1984}}%
}]{%
Timing_of_Human_Sleep}
\APACinsertmetastar {%
Timing_of_Human_Sleep}%
\begin{APACrefauthors}%
Daan, S.%
, Beersma, D\BPBI G\BPBI M.%
\BCBL {}\ \BBA {} Borb{\'e}ly, A\BPBI A.%
\end{APACrefauthors}%
\unskip\
\newblock
\APACrefYearMonthDay{1984}{}{}.
\newblock
{\BBOQ}\APACrefatitle {{Timing of Human Sleep: Recovery Process Gated by a
  Circadian Pacemaker}} {{Timing of Human Sleep: Recovery Process Gated by a
  Circadian Pacemaker}}.{\BBCQ}
\newblock
\APACjournalVolNumPages{{American Journal of Physiology}}{246}{2}{R161-R183}.
\PrintBackRefs{\CurrentBib}

\bibitem [\protect \citeauthoryear {%
De~Jaegher%
\ \BBA {} Di~Paolo%
}{%
De~Jaegher%
\ \BBA {} Di~Paolo%
}{%
{\protect \APACyear {2007}}%
}]{%
Participatory_Sense_Making}
\APACinsertmetastar {%
Participatory_Sense_Making}%
\begin{APACrefauthors}%
De~Jaegher, H.%
\BCBT {}\ \BBA {} Di~Paolo, E.%
\end{APACrefauthors}%
\unskip\
\newblock
\APACrefYearMonthDay{2007}{}{}.
\newblock
{\BBOQ}\APACrefatitle {{Participatory Sense-Making: An Enactive Approach to
  Social Cognition}} {{Participatory Sense-Making: An Enactive Approach to
  Social Cognition}}.{\BBCQ}
\newblock
\APACjournalVolNumPages{{Phenomenology and the Cognitive
  Sciences}}{6}{4}{485-507}.
\PrintBackRefs{\CurrentBib}

\bibitem [\protect \citeauthoryear {%
Deng%
\ \protect \BOthers {.}}{%
Deng%
\ \protect \BOthers {.}}{%
{\protect \APACyear {2026}}%
}]{%
Enhancing_LLMs_with_Cognitive_Affective_Personality_Inference}
\APACinsertmetastar {%
Enhancing_LLMs_with_Cognitive_Affective_Personality_Inference}%
\begin{APACrefauthors}%
Deng, Z.%
, Li, D.%
, Ge, S.%
, Zhang, Z.%
, Zhang, Y.%
\BCBL {}\ \BBA {} Jiang, R.%
\end{APACrefauthors}%
\unskip\
\newblock
\APACrefYearMonthDay{2026}{}{}.
\newblock
{\BBOQ}\APACrefatitle {{Enhancing LLMs with Cognitive-Affective Personality
  Inference for Simulating Human Social-Psychological Behavior}} {{Enhancing
  LLMs with Cognitive-Affective Personality Inference for Simulating Human
  Social-Psychological Behavior}}.{\BBCQ}
\newblock
\APACjournalVolNumPages{{ArXiv}}{2610.08328}{}{}.
\PrintBackRefs{\CurrentBib}

\bibitem [\protect \citeauthoryear {%
Dilthey%
}{%
Dilthey%
}{%
{\protect \APACyear {1977}}%
}]{%
Descriptive_Psychology_and_Historical_Understanding}
\APACinsertmetastar {%
Descriptive_Psychology_and_Historical_Understanding}%
\begin{APACrefauthors}%
Dilthey, W.%
\end{APACrefauthors}%
\unskip\
\newblock
\APACrefYear{1977}.
\newblock
\APACrefbtitle {{Descriptive Psychology and Historical Understanding}}
  {{Descriptive Psychology and Historical Understanding}}.
\newblock
\APACaddressPublisher{{The Hague}}{{Martinus Nijhoff}}.
\newblock
\APACrefnote{{Translated by R. M. Zaner and K. L. Heiges. Original work
  published 1894}}
\PrintBackRefs{\CurrentBib}

\bibitem [\protect \citeauthoryear {%
Fleeson%
\ \BBA {} Jayawickreme%
}{%
Fleeson%
\ \BBA {} Jayawickreme%
}{%
{\protect \APACyear {2015}}%
}]{%
Whole_Trait_Theory}
\APACinsertmetastar {%
Whole_Trait_Theory}%
\begin{APACrefauthors}%
Fleeson, W.%
\BCBT {}\ \BBA {} Jayawickreme, E.%
\end{APACrefauthors}%
\unskip\
\newblock
\APACrefYearMonthDay{2015}{}{}.
\newblock
{\BBOQ}\APACrefatitle {{Whole Trait Theory}} {{Whole Trait Theory}}.{\BBCQ}
\newblock
\APACjournalVolNumPages{{Journal of Research in Personality}}{56}{}{82-92}.
\PrintBackRefs{\CurrentBib}

\bibitem [\protect \citeauthoryear {%
Frederick%
}{%
Frederick%
}{%
{\protect \APACyear {2005}}%
}]{%
Cognitive_Reflection_and_Decision_Making}
\APACinsertmetastar {%
Cognitive_Reflection_and_Decision_Making}%
\begin{APACrefauthors}%
Frederick, S.%
\end{APACrefauthors}%
\unskip\
\newblock
\APACrefYearMonthDay{2005}{}{}.
\newblock
{\BBOQ}\APACrefatitle {{Cognitive Reflection and Decision Making}} {{Cognitive
  Reflection and Decision Making}}.{\BBCQ}
\newblock
\APACjournalVolNumPages{{Journal of Economic Perspectives}}{19}{4}{25-42}.
\PrintBackRefs{\CurrentBib}

\bibitem [\protect \citeauthoryear {%
Freeman%
}{%
Freeman%
}{%
{\protect \APACyear {2007}}%
}]{%
Suspicious_Minds}
\APACinsertmetastar {%
Suspicious_Minds}%
\begin{APACrefauthors}%
Freeman, D.%
\end{APACrefauthors}%
\unskip\
\newblock
\APACrefYearMonthDay{2007}{}{}.
\newblock
{\BBOQ}\APACrefatitle {{Suspicious Minds: The Psychology of Persecutory
  Delusions}} {{Suspicious Minds: The Psychology of Persecutory
  Delusions}}.{\BBCQ}
\newblock
\APACjournalVolNumPages{{Clinical Psychology Review}}{27}{4}{425-457}.
\PrintBackRefs{\CurrentBib}

\bibitem [\protect \citeauthoryear {%
Fuchs%
}{%
Fuchs%
}{%
{\protect \APACyear {2017}}%
}]{%
Intercorporeality_and_Interaffectivity}
\APACinsertmetastar {%
Intercorporeality_and_Interaffectivity}%
\begin{APACrefauthors}%
Fuchs, T.%
\end{APACrefauthors}%
\unskip\
\newblock
\APACrefYearMonthDay{2017}{}{}.
\newblock
{\BBOQ}\APACrefatitle {{Intercorporeality and Interaffectivity}}
  {{Intercorporeality and Interaffectivity}}.{\BBCQ}
\newblock
\BIn{} C.~Meyer, J.~Streeck\BCBL {}\ \BBA {} J\BPBI S.~Jordan\ (\BEDS),
  \APACrefbtitle {{Intercorporeality: Emerging Socialities in Interaction}.}
  {{Intercorporeality: Emerging Socialities in Interaction}.}
\newblock
\APACaddressPublisher{{New York}}{{Oxford University Press}}.
\PrintBackRefs{\CurrentBib}

\bibitem [\protect \citeauthoryear {%
Gebhard%
}{%
Gebhard%
}{%
{\protect \APACyear {2005}}%
}]{%
ALMA_Layered_Model_of_Affect}
\APACinsertmetastar {%
ALMA_Layered_Model_of_Affect}%
\begin{APACrefauthors}%
Gebhard, P.%
\end{APACrefauthors}%
\unskip\
\newblock
\APACrefYearMonthDay{2005}{}{}.
\newblock
{\BBOQ}\APACrefatitle {{ALMA: A Layered Model of Affect}} {{ALMA: A Layered
  Model of Affect}}.{\BBCQ}
\newblock
\BIn{} \APACrefbtitle {{Proceedings of the Fourth International Joint
  Conference on Autonomous Agents and Multiagent Systems}} {{Proceedings of the
  Fourth International Joint Conference on Autonomous Agents and Multiagent
  Systems}}\ (\BPG~29-36).
\PrintBackRefs{\CurrentBib}

\bibitem [\protect \citeauthoryear {%
Hilbig%
\ \BBA {} Zettler%
}{%
Hilbig%
\ \BBA {} Zettler%
}{%
{\protect \APACyear {2009}}%
}]{%
Pillars_of_Cooperation}
\APACinsertmetastar {%
Pillars_of_Cooperation}%
\begin{APACrefauthors}%
Hilbig, B\BPBI E.%
\BCBT {}\ \BBA {} Zettler, I.%
\end{APACrefauthors}%
\unskip\
\newblock
\APACrefYearMonthDay{2009}{}{}.
\newblock
{\BBOQ}\APACrefatitle {{Pillars of Cooperation: Honesty-Humility, Social Value
  Orientations, and Economic Behavior}} {{Pillars of Cooperation:
  Honesty-Humility, Social Value Orientations, and Economic Behavior}}.{\BBCQ}
\newblock
\APACjournalVolNumPages{{Journal of Research in Personality}}{43}{3}{516-519}.
\PrintBackRefs{\CurrentBib}

\bibitem [\protect \citeauthoryear {%
Hull%
}{%
Hull%
}{%
{\protect \APACyear {1943}}%
}]{%
Principles_of_Behavior}
\APACinsertmetastar {%
Principles_of_Behavior}%
\begin{APACrefauthors}%
Hull, C\BPBI L.%
\end{APACrefauthors}%
\unskip\
\newblock
\APACrefYear{1943}.
\newblock
\APACrefbtitle {{Principles of Behavior: An Introduction to Behavior Theory}}
  {{Principles of Behavior: An Introduction to Behavior Theory}}.
\newblock
\APACaddressPublisher{}{{Appleton-Century}}.
\PrintBackRefs{\CurrentBib}

\bibitem [\protect \citeauthoryear {%
Husserl%
}{%
Husserl%
}{%
{\protect \APACyear {1989}}%
}]{%
Ideas_Pertaining_to_a_Pure_Phenomenology_Second_Book}
\APACinsertmetastar {%
Ideas_Pertaining_to_a_Pure_Phenomenology_Second_Book}%
\begin{APACrefauthors}%
Husserl, E.%
\end{APACrefauthors}%
\unskip\
\newblock
\APACrefYear{1989}.
\newblock
\APACrefbtitle {{Ideas Pertaining to a Pure Phenomenology and to a
  Phenomenological Philosophy, Second Book: Studies in the Phenomenology of
  Constitution}} {{Ideas Pertaining to a Pure Phenomenology and to a
  Phenomenological Philosophy, Second Book: Studies in the Phenomenology of
  Constitution}}.
\newblock
\APACaddressPublisher{{Dordrecht}}{{Kluwer Academic Publishers}}.
\newblock
\APACrefnote{{Translated by R. Rojcewicz and A. Schuwer. Original work
  published 1952}}
\PrintBackRefs{\CurrentBib}

\bibitem [\protect \citeauthoryear {%
Jiang%
\ \protect \BOthers {.}}{%
Jiang%
\ \protect \BOthers {.}}{%
{\protect \APACyear {2024}}%
}]{%
PersonaLLM_Express_Personality}
\APACinsertmetastar {%
PersonaLLM_Express_Personality}%
\begin{APACrefauthors}%
Jiang, H.%
, Zhang, X.%
, Cao, X.%
, Breazeal, C.%
, Roy, D.%
\BCBL {}\ \BBA {} Kabbara, J.%
\end{APACrefauthors}%
\unskip\
\newblock
\APACrefYearMonthDay{2024}{}{}.
\newblock
{\BBOQ}\APACrefatitle {{PersonaLLM: Investigating the Ability of Large Language
  Models to Express Personality Traits}} {{PersonaLLM: Investigating the
  Ability of Large Language Models to Express Personality Traits}}.{\BBCQ}
\newblock
\BIn{} \APACrefbtitle {{Findings of the Association for Computational
  Linguistics: NAACL 2024}} {{Findings of the Association for Computational
  Linguistics: NAACL 2024}}\ (\BPG~3605-3627).
\PrintBackRefs{\CurrentBib}

\bibitem [\protect \citeauthoryear {%
Kapur%
}{%
Kapur%
}{%
{\protect \APACyear {2003}}%
}]{%
Psychosis_as_a_State_of_Aberrant_Salience}
\APACinsertmetastar {%
Psychosis_as_a_State_of_Aberrant_Salience}%
\begin{APACrefauthors}%
Kapur, S.%
\end{APACrefauthors}%
\unskip\
\newblock
\APACrefYearMonthDay{2003}{}{}.
\newblock
{\BBOQ}\APACrefatitle {{Psychosis as a State of Aberrant Salience: A Framework
  Linking Biology, Phenomenology, and Pharmacology in Schizophrenia}}
  {{Psychosis as a State of Aberrant Salience: A Framework Linking Biology,
  Phenomenology, and Pharmacology in Schizophrenia}}.{\BBCQ}
\newblock
\APACjournalVolNumPages{{American Journal of Psychiatry}}{160}{1}{13-23}.
\PrintBackRefs{\CurrentBib}

\bibitem [\protect \citeauthoryear {%
Keramati%
\ \BBA {} Gutkin%
}{%
Keramati%
\ \BBA {} Gutkin%
}{%
{\protect \APACyear {2014}}%
}]{%
Homeostatic_Reinforcement_Learning}
\APACinsertmetastar {%
Homeostatic_Reinforcement_Learning}%
\begin{APACrefauthors}%
Keramati, M.%
\BCBT {}\ \BBA {} Gutkin, B.%
\end{APACrefauthors}%
\unskip\
\newblock
\APACrefYearMonthDay{2014}{}{}.
\newblock
{\BBOQ}\APACrefatitle {{Homeostatic Reinforcement Learning for Integrating
  Reward Collection and Physiological Stability}} {{Homeostatic Reinforcement
  Learning for Integrating Reward Collection and Physiological
  Stability}}.{\BBCQ}
\newblock
\APACjournalVolNumPages{{eLife}}{3}{}{e04811}.
\PrintBackRefs{\CurrentBib}

\bibitem [\protect \citeauthoryear {%
Kim%
, Lee%
, Park%
, Lee%
\BCBL {}\ \BBA {} Chong%
}{%
Kim%
\ \protect \BOthers {.}}{%
{\protect \APACyear {2025}}%
}]{%
Humanoid_Artificial_Consciousness}
\APACinsertmetastar {%
Humanoid_Artificial_Consciousness}%
\begin{APACrefauthors}%
Kim, S\BPBI H.%
, Lee, J.%
, Park, D.%
, Lee, S\BPBI Y.%
\BCBL {}\ \BBA {} Chong, Y.%
\end{APACrefauthors}%
\unskip\
\newblock
\APACrefYearMonthDay{2025}{}{}.
\newblock
{\BBOQ}\APACrefatitle {{Humanoid Artificial Consciousness Designed with Large
  Language Model Based on Psychoanalysis and Personality Theory}} {{Humanoid
  Artificial Consciousness Designed with Large Language Model Based on
  Psychoanalysis and Personality Theory}}.{\BBCQ}
\newblock
\APACjournalVolNumPages{{ArXiv}}{2510.09043}{}{}.
\PrintBackRefs{\CurrentBib}

\bibitem [\protect \citeauthoryear {%
Kincaid%
, Fishburne%
, Rogers%
\BCBL {}\ \BBA {} Chissom%
}{%
Kincaid%
\ \protect \BOthers {.}}{%
{\protect \APACyear {1975}}%
}]{%
Derivation_of_New_Readability_Formulas}
\APACinsertmetastar {%
Derivation_of_New_Readability_Formulas}%
\begin{APACrefauthors}%
Kincaid, J\BPBI P.%
, Fishburne, R\BPBI P.%
, Rogers, R\BPBI L.%
\BCBL {}\ \BBA {} Chissom, B\BPBI S.%
\end{APACrefauthors}%
\unskip\
\newblock
\APACrefYearMonthDay{1975}{}{}.
\newblock
\APACrefbtitle {{Derivation of New Readability Formulas (Automated Readability
  Index, Fog Count and Flesch Reading Ease Formula) for Navy Enlisted
  Personnel}} {{Derivation of New Readability Formulas (Automated Readability
  Index, Fog Count and Flesch Reading Ease Formula) for Navy Enlisted
  Personnel}}\ \APACbVolEdTR {}{{Research Branch Report}\ \BNUM\ 8-75}.
\newblock
\APACaddressInstitution{{Millington, TN}}{{Naval Technical Training Command}}.
\PrintBackRefs{\CurrentBib}

\bibitem [\protect \citeauthoryear {%
Kne{\v{z}}evi{\'c}%
\ \protect \BOthers {.}}{%
Kne{\v{z}}evi{\'c}%
\ \protect \BOthers {.}}{%
{\protect \APACyear {2016}}%
}]{%
Towards_a_Personality_Model_Encompassing_Disintegration}
\APACinsertmetastar {%
Towards_a_Personality_Model_Encompassing_Disintegration}%
\begin{APACrefauthors}%
Kne{\v{z}}evi{\'c}, G.%
, Lazarevi{\'c}, L\BPBI B.%
, Bosnjak, M.%
, Puri{\'c}, D.%
, Petrovi{\'c}, B.%
, Teovanovi{\'c}, P.%
\BDBL {}Bodro{\v{z}}a, B.%
\end{APACrefauthors}%
\unskip\
\newblock
\APACrefYearMonthDay{2016}{}{}.
\newblock
{\BBOQ}\APACrefatitle {{Towards a Personality Model Encompassing a
  Disintegration Factor Separate From the Big Five Traits: A Meta-Analysis of
  the Empirical Evidence}} {{Towards a Personality Model Encompassing a
  Disintegration Factor Separate From the Big Five Traits: A Meta-Analysis of
  the Empirical Evidence}}.{\BBCQ}
\newblock
\APACjournalVolNumPages{{Personality and Individual
  Differences}}{95}{}{214-222}.
\PrintBackRefs{\CurrentBib}

\bibitem [\protect \citeauthoryear {%
Kne{\v{z}}evi{\'c}%
, Savi{\'c}%
, Kutle{\v{s}}i{\'c}%
\BCBL {}\ \BBA {} Opa{\v{c}}i{\'c}%
}{%
Kne{\v{z}}evi{\'c}%
\ \protect \BOthers {.}}{%
{\protect \APACyear {2017}}%
}]{%
Disintegration_A_Reconceptualization}
\APACinsertmetastar {%
Disintegration_A_Reconceptualization}%
\begin{APACrefauthors}%
Kne{\v{z}}evi{\'c}, G.%
, Savi{\'c}, D.%
, Kutle{\v{s}}i{\'c}, V.%
\BCBL {}\ \BBA {} Opa{\v{c}}i{\'c}, G.%
\end{APACrefauthors}%
\unskip\
\newblock
\APACrefYearMonthDay{2017}{}{}.
\newblock
{\BBOQ}\APACrefatitle {{Disintegration: A Reconceptualization of Psychosis
  Proneness as a Personality Trait Separate From the Big Five}}
  {{Disintegration: A Reconceptualization of Psychosis Proneness as a
  Personality Trait Separate From the Big Five}}.{\BBCQ}
\newblock
\APACjournalVolNumPages{{Journal of Research in Personality}}{70}{}{187-201}.
\PrintBackRefs{\CurrentBib}

\bibitem [\protect \citeauthoryear {%
Korzybski%
}{%
Korzybski%
}{%
{\protect \APACyear {1933}}%
}]{%
Science_and_Sanity}
\APACinsertmetastar {%
Science_and_Sanity}%
\begin{APACrefauthors}%
Korzybski, A.%
\end{APACrefauthors}%
\unskip\
\newblock
\APACrefYear{1933}.
\newblock
\APACrefbtitle {{Science and Sanity: An Introduction to Non-Aristotelian
  Systems and General Semantics}} {{Science and Sanity: An Introduction to
  Non-Aristotelian Systems and General Semantics}}.
\newblock
\APACaddressPublisher{{Lancaster, PA}}{{International Non-Aristotelian Library
  Publishing Company}}.
\PrintBackRefs{\CurrentBib}

\bibitem [\protect \citeauthoryear {%
Kwapil%
\ \BBA {} Barrantes-Vidal%
}{%
Kwapil%
\ \BBA {} Barrantes-Vidal%
}{%
{\protect \APACyear {2015}}%
}]{%
Schizotypy_New_Dimensions}
\APACinsertmetastar {%
Schizotypy_New_Dimensions}%
\begin{APACrefauthors}%
Kwapil, T\BPBI R.%
\BCBT {}\ \BBA {} Barrantes-Vidal, N.%
\end{APACrefauthors}%
\unskip\
\newblock
\APACrefYearMonthDay{2015}{}{}.
\newblock
{\BBOQ}\APACrefatitle {{Schizotypy: Looking Back and Moving Forward}}
  {{Schizotypy: Looking Back and Moving Forward}}.{\BBCQ}
\newblock
\APACjournalVolNumPages{{Schizophrenia Bulletin}}{41}{Suppl 2}{S366-S373}.
\PrintBackRefs{\CurrentBib}

\bibitem [\protect \citeauthoryear {%
K.~Lee%
\ \BBA {} Ashton%
}{%
K.~Lee%
\ \BBA {} Ashton%
}{%
{\protect \APACyear {2005}}%
}]{%
Psychopathy_Machiavellianism_and_Narcissism_in_HEXACO}
\APACinsertmetastar {%
Psychopathy_Machiavellianism_and_Narcissism_in_HEXACO}%
\begin{APACrefauthors}%
Lee, K.%
\BCBT {}\ \BBA {} Ashton, M\BPBI C.%
\end{APACrefauthors}%
\unskip\
\newblock
\APACrefYearMonthDay{2005}{}{}.
\newblock
{\BBOQ}\APACrefatitle {{Psychopathy, Machiavellianism, and Narcissism in the
  Five-Factor Model and the HEXACO Model of Personality Structure}}
  {{Psychopathy, Machiavellianism, and Narcissism in the Five-Factor Model and
  the HEXACO Model of Personality Structure}}.{\BBCQ}
\newblock
\APACjournalVolNumPages{{Personality and Individual
  Differences}}{38}{7}{1571-1582}.
\PrintBackRefs{\CurrentBib}

\bibitem [\protect \citeauthoryear {%
K.~Lee%
\ \BBA {} Ashton%
}{%
K.~Lee%
\ \BBA {} Ashton%
}{%
{\protect \APACyear {2018}}%
}]{%
Psychometric_Properties_of_the_HEXACO_100}
\APACinsertmetastar {%
Psychometric_Properties_of_the_HEXACO_100}%
\begin{APACrefauthors}%
Lee, K.%
\BCBT {}\ \BBA {} Ashton, M\BPBI C.%
\end{APACrefauthors}%
\unskip\
\newblock
\APACrefYearMonthDay{2018}{}{}.
\newblock
{\BBOQ}\APACrefatitle {{Psychometric Properties of the HEXACO-100}}
  {{Psychometric Properties of the HEXACO-100}}.{\BBCQ}
\newblock
\APACjournalVolNumPages{{Assessment}}{25}{5}{543-556}.
\PrintBackRefs{\CurrentBib}

\bibitem [\protect \citeauthoryear {%
S.~Lee%
\ \protect \BOthers {.}}{%
S.~Lee%
\ \protect \BOthers {.}}{%
{\protect \APACyear {2025}}%
}]{%
TRAIT_Distinct_Consistent_Personality}
\APACinsertmetastar {%
TRAIT_Distinct_Consistent_Personality}%
\begin{APACrefauthors}%
Lee, S.%
, Lim, S.%
, Han, S.%
, Oh, G.%
, Chae, H.%
, Chung, J.%
\BDBL {}Yu, Y.%
\end{APACrefauthors}%
\unskip\
\newblock
\APACrefYearMonthDay{2025}{}{}.
\newblock
{\BBOQ}\APACrefatitle {{Do LLMs Have Distinct and Consistent Personality?
  TRAIT: Personality Testset designed for LLMs with Psychometrics}} {{Do LLMs
  Have Distinct and Consistent Personality? TRAIT: Personality Testset designed
  for LLMs with Psychometrics}}.{\BBCQ}
\newblock
\BIn{} \APACrefbtitle {{Findings of the Association for Computational
  Linguistics: NAACL 2025}} {{Findings of the Association for Computational
  Linguistics: NAACL 2025}}\ (\BPG~8412-8452).
\PrintBackRefs{\CurrentBib}

\bibitem [\protect \citeauthoryear {%
Li%
\ \protect \BOthers {.}}{%
Li%
\ \protect \BOthers {.}}{%
{\protect \APACyear {2025}}%
}]{%
BIG5_CHAT_Shaping_Personalities}
\APACinsertmetastar {%
BIG5_CHAT_Shaping_Personalities}%
\begin{APACrefauthors}%
Li, W.%
, Liu, J.%
, Liu, A.%
, Zhou, X.%
, Diab, M\BPBI T.%
\BCBL {}\ \BBA {} Sap, M.%
\end{APACrefauthors}%
\unskip\
\newblock
\APACrefYearMonthDay{2025}{}{}.
\newblock
{\BBOQ}\APACrefatitle {{BIG5-CHAT: Shaping LLM Personalities Through Training
  on Human-Grounded Data}} {{BIG5-CHAT: Shaping LLM Personalities Through
  Training on Human-Grounded Data}}.{\BBCQ}
\newblock
\BIn{} \APACrefbtitle {{Proceedings of the 63rd Annual Meeting of the
  Association for Computational Linguistics}} {{Proceedings of the 63rd Annual
  Meeting of the Association for Computational Linguistics}}\
  (\BPG~20434-20471).
\PrintBackRefs{\CurrentBib}

\bibitem [\protect \citeauthoryear {%
Lim%
\ \BBA {} Dinges%
}{%
Lim%
\ \BBA {} Dinges%
}{%
{\protect \APACyear {2010}}%
}]{%
A_Meta-Analysis_of_the_Impact_of_Short-Term_Sleep_Deprivation}
\APACinsertmetastar {%
A_Meta-Analysis_of_the_Impact_of_Short-Term_Sleep_Deprivation}%
\begin{APACrefauthors}%
Lim, J.%
\BCBT {}\ \BBA {} Dinges, D\BPBI F.%
\end{APACrefauthors}%
\unskip\
\newblock
\APACrefYearMonthDay{2010}{}{}.
\newblock
{\BBOQ}\APACrefatitle {{A Meta-Analysis of the Impact of Short-Term Sleep
  Deprivation on Cognitive Variables}} {{A Meta-Analysis of the Impact of
  Short-Term Sleep Deprivation on Cognitive Variables}}.{\BBCQ}
\newblock
\APACjournalVolNumPages{{Psychological Bulletin}}{136}{3}{375-389}.
\PrintBackRefs{\CurrentBib}

\bibitem [\protect \citeauthoryear {%
Lord%
}{%
Lord%
}{%
{\protect \APACyear {1980}}%
}]{%
Applications_of_Item_Response_Theory}
\APACinsertmetastar {%
Applications_of_Item_Response_Theory}%
\begin{APACrefauthors}%
Lord, F\BPBI M.%
\end{APACrefauthors}%
\unskip\
\newblock
\APACrefYear{1980}.
\newblock
\APACrefbtitle {{Applications of Item Response Theory to Practical Testing
  Problems}} {{Applications of Item Response Theory to Practical Testing
  Problems}}.
\newblock
\APACaddressPublisher{}{{Lawrence Erlbaum Associates}}.
\PrintBackRefs{\CurrentBib}

\bibitem [\protect \citeauthoryear {%
Lorenzo-Seva%
\ \BBA {} ten Berge%
}{%
Lorenzo-Seva%
\ \BBA {} ten Berge%
}{%
{\protect \APACyear {2006}}%
}]{%
Tuckers_Congruence_Coefficient}
\APACinsertmetastar {%
Tuckers_Congruence_Coefficient}%
\begin{APACrefauthors}%
Lorenzo-Seva, U.%
\BCBT {}\ \BBA {} ten Berge, J\BPBI M\BPBI F.%
\end{APACrefauthors}%
\unskip\
\newblock
\APACrefYearMonthDay{2006}{}{}.
\newblock
{\BBOQ}\APACrefatitle {{Tucker's Congruence Coefficient as a Meaningful Index
  of Factor Similarity}} {{Tucker's Congruence Coefficient as a Meaningful
  Index of Factor Similarity}}.{\BBCQ}
\newblock
\APACjournalVolNumPages{{Methodology}}{2}{2}{57-64}.
\PrintBackRefs{\CurrentBib}

\bibitem [\protect \citeauthoryear {%
Lulla%
, Collins%
, Parekh%
, Hagendorff%
\BCBL {}\ \BBA {} Kaplan%
}{%
Lulla%
\ \protect \BOthers {.}}{%
{\protect \APACyear {2026}}%
}]{%
Dark_Triad_Model_Organisms}
\APACinsertmetastar {%
Dark_Triad_Model_Organisms}%
\begin{APACrefauthors}%
Lulla, R.%
, Collins, F.%
, Parekh, S.%
, Hagendorff, T.%
\BCBL {}\ \BBA {} Kaplan, J.%
\end{APACrefauthors}%
\unskip\
\newblock
\APACrefYearMonthDay{2026}{}{}.
\newblock
{\BBOQ}\APACrefatitle {{``Dark Triad'' Model Organisms of Misalignment: Narrow
  Fine-Tuning Mirrors Human Antisocial Behavior}} {{``Dark Triad'' Model
  Organisms of Misalignment: Narrow Fine-Tuning Mirrors Human Antisocial
  Behavior}}.{\BBCQ}
\newblock
\APACjournalVolNumPages{{ArXiv}}{2603.06816}{}{}.
\PrintBackRefs{\CurrentBib}

\bibitem [\protect \citeauthoryear {%
MacCormack%
\ \BBA {} Lindquist%
}{%
MacCormack%
\ \BBA {} Lindquist%
}{%
{\protect \APACyear {2019}}%
}]{%
Feeling_Hangry}
\APACinsertmetastar {%
Feeling_Hangry}%
\begin{APACrefauthors}%
MacCormack, J\BPBI K.%
\BCBT {}\ \BBA {} Lindquist, K\BPBI A.%
\end{APACrefauthors}%
\unskip\
\newblock
\APACrefYearMonthDay{2019}{}{}.
\newblock
{\BBOQ}\APACrefatitle {{Feeling Hangry? When Hunger Is Conceptualized as
  Emotion}} {{Feeling Hangry? When Hunger Is Conceptualized as
  Emotion}}.{\BBCQ}
\newblock
\APACjournalVolNumPages{{Emotion}}{19}{2}{301-319}.
\PrintBackRefs{\CurrentBib}

\bibitem [\protect \citeauthoryear {%
Mao%
\ \protect \BOthers {.}}{%
Mao%
\ \protect \BOthers {.}}{%
{\protect \APACyear {2023}}%
}]{%
Editing_Personality_LLMs}
\APACinsertmetastar {%
Editing_Personality_LLMs}%
\begin{APACrefauthors}%
Mao, S.%
, Wang, X.%
, Wang, M.%
, Jiang, Y.%
, Xie, P.%
, Huang, F.%
\BCBL {}\ \BBA {} Zhang, N.%
\end{APACrefauthors}%
\unskip\
\newblock
\APACrefYearMonthDay{2023}{}{}.
\newblock
{\BBOQ}\APACrefatitle {{Editing Personality for Large Language Models}}
  {{Editing Personality for Large Language Models}}.{\BBCQ}
\newblock
\APACjournalVolNumPages{{ArXiv}}{2310.02168}{}{}.
\PrintBackRefs{\CurrentBib}

\bibitem [\protect \citeauthoryear {%
McAdams%
\ \BBA {} McLean%
}{%
McAdams%
\ \BBA {} McLean%
}{%
{\protect \APACyear {2013}}%
}]{%
Narrative_Identity}
\APACinsertmetastar {%
Narrative_Identity}%
\begin{APACrefauthors}%
McAdams, D\BPBI P.%
\BCBT {}\ \BBA {} McLean, K\BPBI C.%
\end{APACrefauthors}%
\unskip\
\newblock
\APACrefYearMonthDay{2013}{}{}.
\newblock
{\BBOQ}\APACrefatitle {{Narrative Identity}} {{Narrative Identity}}.{\BBCQ}
\newblock
\APACjournalVolNumPages{{Current Directions in Psychological
  Science}}{22}{3}{233-238}.
\PrintBackRefs{\CurrentBib}

\bibitem [\protect \citeauthoryear {%
McGrew%
}{%
McGrew%
}{%
{\protect \APACyear {2009}}%
}]{%
CHC_Theory_and_the_Human_Cognitive_Abilities_Project}
\APACinsertmetastar {%
CHC_Theory_and_the_Human_Cognitive_Abilities_Project}%
\begin{APACrefauthors}%
McGrew, K\BPBI S.%
\end{APACrefauthors}%
\unskip\
\newblock
\APACrefYearMonthDay{2009}{}{}.
\newblock
{\BBOQ}\APACrefatitle {{CHC Theory and the Human Cognitive Abilities Project:
  Standing on the Shoulders of the Giants of Psychometric Intelligence
  Research}} {{CHC Theory and the Human Cognitive Abilities Project: Standing
  on the Shoulders of the Giants of Psychometric Intelligence
  Research}}.{\BBCQ}
\newblock
\APACjournalVolNumPages{{Intelligence}}{37}{1}{1-10}.
\PrintBackRefs{\CurrentBib}

\bibitem [\protect \citeauthoryear {%
Mehrabian%
}{%
Mehrabian%
}{%
{\protect \APACyear {1996}}%
}]{%
Pleasure_Arousal_Dominance_A_General_Framework}
\APACinsertmetastar {%
Pleasure_Arousal_Dominance_A_General_Framework}%
\begin{APACrefauthors}%
Mehrabian, A.%
\end{APACrefauthors}%
\unskip\
\newblock
\APACrefYearMonthDay{1996}{}{}.
\newblock
{\BBOQ}\APACrefatitle {{Pleasure-Arousal-Dominance: A General Framework for
  Describing and Measuring Individual Differences in Temperament}}
  {{Pleasure-Arousal-Dominance: A General Framework for Describing and
  Measuring Individual Differences in Temperament}}.{\BBCQ}
\newblock
\APACjournalVolNumPages{{Current Psychology}}{14}{4}{261-292}.
\PrintBackRefs{\CurrentBib}

\bibitem [\protect \citeauthoryear {%
Mercer%
, Martin%
\BCBL {}\ \BBA {} Swatton%
}{%
Mercer%
\ \protect \BOthers {.}}{%
{\protect \APACyear {2025}}%
}]{%
Applying_Psychometrics_HEXACO_Generative_Agents}
\APACinsertmetastar {%
Applying_Psychometrics_HEXACO_Generative_Agents}%
\begin{APACrefauthors}%
Mercer, S.%
, Martin, D\BPBI P.%
\BCBL {}\ \BBA {} Swatton, P.%
\end{APACrefauthors}%
\unskip\
\newblock
\APACrefYearMonthDay{2025}{}{}.
\newblock
{\BBOQ}\APACrefatitle {{Applying Psychometrics to Large Language Model
  Simulated Populations: Recreating the HEXACO Personality Inventory Experiment
  with Generative Agents}} {{Applying Psychometrics to Large Language Model
  Simulated Populations: Recreating the HEXACO Personality Inventory Experiment
  with Generative Agents}}.{\BBCQ}
\newblock
\APACjournalVolNumPages{{ArXiv}}{2508.00742}{}{}.
\PrintBackRefs{\CurrentBib}

\bibitem [\protect \citeauthoryear {%
Merleau-Ponty%
}{%
Merleau-Ponty%
}{%
{\protect \APACyear {2012}}%
}]{%
Phenomenology_of_Perception}
\APACinsertmetastar {%
Phenomenology_of_Perception}%
\begin{APACrefauthors}%
Merleau-Ponty, M.%
\end{APACrefauthors}%
\unskip\
\newblock
\APACrefYear{2012}.
\newblock
\APACrefbtitle {{Phenomenology of Perception}} {{Phenomenology of Perception}}.
\newblock
\APACaddressPublisher{{London}}{{Routledge}}.
\newblock
\APACrefnote{{Translated by D. A. Landes. Original work published 1945}}
\PrintBackRefs{\CurrentBib}

\bibitem [\protect \citeauthoryear {%
Mili{\v c}ka%
\ \protect \BOthers {.}}{%
Mili{\v c}ka%
\ \protect \BOthers {.}}{%
{\protect \APACyear {2024}}%
}]{%
Downplay_Cognitive_Abilities_Persona}
\APACinsertmetastar {%
Downplay_Cognitive_Abilities_Persona}%
\begin{APACrefauthors}%
Mili{\v c}ka, J.%
, Marklov{\'a}, A.%
, VanSlambrouck, K.%
, Posp{\'i}{\v s}ilov{\'a}, E.%
, {\v S}imsov{\'a}, J.%
, Harvan, S.%
\BCBL {}\ \BBA {} Drobil, O.%
\end{APACrefauthors}%
\unskip\
\newblock
\APACrefYearMonthDay{2024}{}{}.
\newblock
{\BBOQ}\APACrefatitle {{Large Language Models Are Able to Downplay Their
  Cognitive Abilities to Fit the Persona They Simulate}} {{Large Language
  Models Are Able to Downplay Their Cognitive Abilities to Fit the Persona They
  Simulate}}.{\BBCQ}
\newblock
\APACjournalVolNumPages{{PLOS ONE}}{19}{3}{e0298522}.
\PrintBackRefs{\CurrentBib}

\bibitem [\protect \citeauthoryear {%
Miotto%
, Rossberg%
\BCBL {}\ \BBA {} Kleinberg%
}{%
Miotto%
\ \protect \BOthers {.}}{%
{\protect \APACyear {2022}}%
}]{%
Who_is_GPT3_Personality_Values}
\APACinsertmetastar {%
Who_is_GPT3_Personality_Values}%
\begin{APACrefauthors}%
Miotto, M.%
, Rossberg, N.%
\BCBL {}\ \BBA {} Kleinberg, B.%
\end{APACrefauthors}%
\unskip\
\newblock
\APACrefYearMonthDay{2022}{}{}.
\newblock
{\BBOQ}\APACrefatitle {{Who is GPT-3? An Exploration of Personality, Values and
  Demographics}} {{Who is GPT-3? An Exploration of Personality, Values and
  Demographics}}.{\BBCQ}
\newblock
\BIn{} \APACrefbtitle {{Proceedings of the Fifth Workshop on Natural Language
  Processing and Computational Social Science}} {{Proceedings of the Fifth
  Workshop on Natural Language Processing and Computational Social Science}}\
  (\BPG~218-227).
\PrintBackRefs{\CurrentBib}

\bibitem [\protect \citeauthoryear {%
Mischel%
\ \BBA {} Shoda%
}{%
Mischel%
\ \BBA {} Shoda%
}{%
{\protect \APACyear {1995}}%
}]{%
A_Cognitive-Affective_System_Theory_of_Personality}
\APACinsertmetastar {%
A_Cognitive-Affective_System_Theory_of_Personality}%
\begin{APACrefauthors}%
Mischel, W.%
\BCBT {}\ \BBA {} Shoda, Y.%
\end{APACrefauthors}%
\unskip\
\newblock
\APACrefYearMonthDay{1995}{}{}.
\newblock
{\BBOQ}\APACrefatitle {{A Cognitive-Affective System Theory of Personality:
  Reconceptualizing Situations, Dispositions, Dynamics, and Invariance in
  Personality Structure}} {{A Cognitive-Affective System Theory of Personality:
  Reconceptualizing Situations, Dispositions, Dynamics, and Invariance in
  Personality Structure}}.{\BBCQ}
\newblock
\APACjournalVolNumPages{{Psychological Review}}{102}{2}{246-268}.
\PrintBackRefs{\CurrentBib}

\bibitem [\protect \citeauthoryear {%
Moshagen%
, Hilbig%
\BCBL {}\ \BBA {} Zettler%
}{%
Moshagen%
\ \protect \BOthers {.}}{%
{\protect \APACyear {2018}}%
}]{%
The_Dark_Core_of_Personality}
\APACinsertmetastar {%
The_Dark_Core_of_Personality}%
\begin{APACrefauthors}%
Moshagen, M.%
, Hilbig, B\BPBI E.%
\BCBL {}\ \BBA {} Zettler, I.%
\end{APACrefauthors}%
\unskip\
\newblock
\APACrefYearMonthDay{2018}{}{}.
\newblock
{\BBOQ}\APACrefatitle {{The Dark Core of Personality}} {{The Dark Core of
  Personality}}.{\BBCQ}
\newblock
\APACjournalVolNumPages{{Psychological Review}}{125}{5}{656-688}.
\PrintBackRefs{\CurrentBib}

\bibitem [\protect \citeauthoryear {%
Ortony%
, Clore%
\BCBL {}\ \BBA {} Collins%
}{%
Ortony%
\ \protect \BOthers {.}}{%
{\protect \APACyear {1988}}%
}]{%
The_Cognitive_Structure_of_Emotions}
\APACinsertmetastar {%
The_Cognitive_Structure_of_Emotions}%
\begin{APACrefauthors}%
Ortony, A.%
, Clore, G\BPBI L.%
\BCBL {}\ \BBA {} Collins, A.%
\end{APACrefauthors}%
\unskip\
\newblock
\APACrefYear{1988}.
\newblock
\APACrefbtitle {{The Cognitive Structure of Emotions}} {{The Cognitive
  Structure of Emotions}}.
\newblock
\APACaddressPublisher{}{{Cambridge University Press}}.
\PrintBackRefs{\CurrentBib}

\bibitem [\protect \citeauthoryear {%
Packer%
\ \protect \BOthers {.}}{%
Packer%
\ \protect \BOthers {.}}{%
{\protect \APACyear {2023}}%
}]{%
MemGPT_Towards_LLMs}
\APACinsertmetastar {%
MemGPT_Towards_LLMs}%
\begin{APACrefauthors}%
Packer, C.%
, Wooders, S.%
, Lin, K.%
, Fang, V.%
, Patil, S\BPBI G.%
, Stoica, I.%
\BCBL {}\ \BBA {} Gonzalez, J\BPBI E.%
\end{APACrefauthors}%
\unskip\
\newblock
\APACrefYearMonthDay{2023}{}{}.
\newblock
{\BBOQ}\APACrefatitle {{MemGPT: Towards LLMs as Operating Systems}} {{MemGPT:
  Towards LLMs as Operating Systems}}.{\BBCQ}
\newblock
\APACjournalVolNumPages{{ArXiv}}{2310.08560}{}{}.
\PrintBackRefs{\CurrentBib}

\bibitem [\protect \citeauthoryear {%
Park%
\ \protect \BOthers {.}}{%
Park%
\ \protect \BOthers {.}}{%
{\protect \APACyear {2023}}%
}]{%
Generative_Agents_Interactive_Simulacra}
\APACinsertmetastar {%
Generative_Agents_Interactive_Simulacra}%
\begin{APACrefauthors}%
Park, J\BPBI S.%
, O'Brien, J\BPBI C.%
, Cai, C\BPBI J.%
, Morris, M\BPBI R.%
, Liang, P.%
\BCBL {}\ \BBA {} Bernstein, M\BPBI S.%
\end{APACrefauthors}%
\unskip\
\newblock
\APACrefYearMonthDay{2023}{}{}.
\newblock
{\BBOQ}\APACrefatitle {{Generative Agents: Interactive Simulacra of Human
  Behavior}} {{Generative Agents: Interactive Simulacra of Human
  Behavior}}.{\BBCQ}
\newblock
\BIn{} \APACrefbtitle {{Proceedings of the 36th Annual ACM Symposium on User
  Interface Software and Technology}} {{Proceedings of the 36th Annual ACM
  Symposium on User Interface Software and Technology}}\ (\BPG~1-22).
\PrintBackRefs{\CurrentBib}

\bibitem [\protect \citeauthoryear {%
Park%
\ \protect \BOthers {.}}{%
Park%
\ \protect \BOthers {.}}{%
{\protect \APACyear {2024}}%
}]{%
Generative_Agent_Simulations_1000_People}
\APACinsertmetastar {%
Generative_Agent_Simulations_1000_People}%
\begin{APACrefauthors}%
Park, J\BPBI S.%
, Zou, C\BPBI Q.%
, Kamphorst, J.%
, Egan, N.%
, Shaw, A.%
, Hill, B\BPBI M.%
\BDBL {}Bernstein, M\BPBI S.%
\end{APACrefauthors}%
\unskip\
\newblock
\APACrefYearMonthDay{2024}{}{}.
\newblock
{\BBOQ}\APACrefatitle {{Generative Agent Simulations of 1,000 People}}
  {{Generative Agent Simulations of 1,000 People}}.{\BBCQ}
\newblock
\APACjournalVolNumPages{{ArXiv}}{2411.10109}{}{}.
\PrintBackRefs{\CurrentBib}

\bibitem [\protect \citeauthoryear {%
Paulhus%
, Buckels%
, Trapnell%
\BCBL {}\ \BBA {} Jones%
}{%
Paulhus%
\ \protect \BOthers {.}}{%
{\protect \APACyear {2021}}%
}]{%
The_Short_Dark_Tetrad}
\APACinsertmetastar {%
The_Short_Dark_Tetrad}%
\begin{APACrefauthors}%
Paulhus, D\BPBI L.%
, Buckels, E\BPBI E.%
, Trapnell, P\BPBI D.%
\BCBL {}\ \BBA {} Jones, D\BPBI N.%
\end{APACrefauthors}%
\unskip\
\newblock
\APACrefYearMonthDay{2021}{}{}.
\newblock
{\BBOQ}\APACrefatitle {{Screening for Dark Personalities: The Short Dark Tetrad
  (SD4)}} {{Screening for Dark Personalities: The Short Dark Tetrad
  (SD4)}}.{\BBCQ}
\newblock
\APACjournalVolNumPages{{European Journal of Psychological
  Assessment}}{37}{3}{208-222}.
\PrintBackRefs{\CurrentBib}

\bibitem [\protect \citeauthoryear {%
Paulhus%
\ \BBA {} Williams%
}{%
Paulhus%
\ \BBA {} Williams%
}{%
{\protect \APACyear {2002}}%
}]{%
The_Dark_Triad_of_Personality}
\APACinsertmetastar {%
The_Dark_Triad_of_Personality}%
\begin{APACrefauthors}%
Paulhus, D\BPBI L.%
\BCBT {}\ \BBA {} Williams, K\BPBI M.%
\end{APACrefauthors}%
\unskip\
\newblock
\APACrefYearMonthDay{2002}{}{}.
\newblock
{\BBOQ}\APACrefatitle {{The Dark Triad of Personality: Narcissism,
  Machiavellianism, and Psychopathy}} {{The Dark Triad of Personality:
  Narcissism, Machiavellianism, and Psychopathy}}.{\BBCQ}
\newblock
\APACjournalVolNumPages{{Journal of Research in Personality}}{36}{6}{556-563}.
\PrintBackRefs{\CurrentBib}

\bibitem [\protect \citeauthoryear {%
Peng%
\ \protect \BOthers {.}}{%
Peng%
\ \protect \BOthers {.}}{%
{\protect \APACyear {2025}}%
}]{%
Digital_Twins_Funhouse_Mirrors}
\APACinsertmetastar {%
Digital_Twins_Funhouse_Mirrors}%
\begin{APACrefauthors}%
Peng, T.%
, Gui, G.%
, Brucks, M.%
, Merlau, D\BPBI J.%
, Fan, G\BPBI J.%
, Sliman, M\BPBI B.%
\BDBL {}Toubia, O.%
\end{APACrefauthors}%
\unskip\
\newblock
\APACrefYearMonthDay{2025}{}{}.
\newblock
{\BBOQ}\APACrefatitle {{Digital Twins are Funhouse Mirrors: Five Systematic
  Distortions}} {{Digital Twins are Funhouse Mirrors: Five Systematic
  Distortions}}.{\BBCQ}
\newblock
\APACjournalVolNumPages{{ArXiv}}{2509.19088}{}{}.
\PrintBackRefs{\CurrentBib}

\bibitem [\protect \citeauthoryear {%
Penke%
\ \BBA {} Asendorpf%
}{%
Penke%
\ \BBA {} Asendorpf%
}{%
{\protect \APACyear {2008}}%
}]{%
The_Revised_Sociosexual_Orientation_Inventory}
\APACinsertmetastar {%
The_Revised_Sociosexual_Orientation_Inventory}%
\begin{APACrefauthors}%
Penke, L.%
\BCBT {}\ \BBA {} Asendorpf, J\BPBI B.%
\end{APACrefauthors}%
\unskip\
\newblock
\APACrefYearMonthDay{2008}{}{}.
\newblock
{\BBOQ}\APACrefatitle {{Beyond Global Sociosexual Orientations: A More
  Differentiated Look at Sociosexuality and Its Effects on Courtship and
  Romantic Relationships}} {{Beyond Global Sociosexual Orientations: A More
  Differentiated Look at Sociosexuality and Its Effects on Courtship and
  Romantic Relationships}}.{\BBCQ}
\newblock
\APACjournalVolNumPages{{Journal of Personality and Social
  Psychology}}{95}{5}{1113-1135}.
\PrintBackRefs{\CurrentBib}

\bibitem [\protect \citeauthoryear {%
Piao%
\ \protect \BOthers {.}}{%
Piao%
\ \protect \BOthers {.}}{%
{\protect \APACyear {2025}}%
}]{%
AgentSociety_Large_Scale_Simulation}
\APACinsertmetastar {%
AgentSociety_Large_Scale_Simulation}%
\begin{APACrefauthors}%
Piao, J.%
, Yan, Y.%
, Zhang, J.%
, Li, N.%
, Yan, J.%
, Lan, X.%
\BDBL {}Li, Y.%
\end{APACrefauthors}%
\unskip\
\newblock
\APACrefYearMonthDay{2025}{}{}.
\newblock
{\BBOQ}\APACrefatitle {{AgentSociety: Large-Scale Simulation of LLM-Driven
  Generative Agents Advances Understanding of Human Behaviors and Society}}
  {{AgentSociety: Large-Scale Simulation of LLM-Driven Generative Agents
  Advances Understanding of Human Behaviors and Society}}.{\BBCQ}
\newblock
\APACjournalVolNumPages{{ArXiv}}{2502.08691}{}{}.
\PrintBackRefs{\CurrentBib}

\bibitem [\protect \citeauthoryear {%
Rimsky%
\ \protect \BOthers {.}}{%
Rimsky%
\ \protect \BOthers {.}}{%
{\protect \APACyear {2024}}%
}]{%
Steering_Llama_2_Contrastive_Activation_Addition}
\APACinsertmetastar {%
Steering_Llama_2_Contrastive_Activation_Addition}%
\begin{APACrefauthors}%
Rimsky, N.%
, Gabrieli, N.%
, Schulz, J.%
, Tong, M.%
, Hubinger, E.%
\BCBL {}\ \BBA {} Turner, A.%
\end{APACrefauthors}%
\unskip\
\newblock
\APACrefYearMonthDay{2024}{}{}.
\newblock
{\BBOQ}\APACrefatitle {{Steering Llama 2 via Contrastive Activation Addition}}
  {{Steering Llama 2 via Contrastive Activation Addition}}.{\BBCQ}
\newblock
\BIn{} \APACrefbtitle {{Proceedings of the 62nd Annual Meeting of the
  Association for Computational Linguistics}} {{Proceedings of the 62nd Annual
  Meeting of the Association for Computational Linguistics}}\
  (\BPG~15504-15522).
\PrintBackRefs{\CurrentBib}

\bibitem [\protect \citeauthoryear {%
Russell%
}{%
Russell%
}{%
{\protect \APACyear {1980}}%
}]{%
A_Circumplex_Model_of_Affect}
\APACinsertmetastar {%
A_Circumplex_Model_of_Affect}%
\begin{APACrefauthors}%
Russell, J\BPBI A.%
\end{APACrefauthors}%
\unskip\
\newblock
\APACrefYearMonthDay{1980}{}{}.
\newblock
{\BBOQ}\APACrefatitle {{A Circumplex Model of Affect}} {{A Circumplex Model of
  Affect}}.{\BBCQ}
\newblock
\APACjournalVolNumPages{{Journal of Personality and Social
  Psychology}}{39}{6}{1161-1178}.
\PrintBackRefs{\CurrentBib}

\bibitem [\protect \citeauthoryear {%
Ryan%
\ \BBA {} Deci%
}{%
Ryan%
\ \BBA {} Deci%
}{%
{\protect \APACyear {2000}}%
}]{%
Self-Determination_Theory}
\APACinsertmetastar {%
Self-Determination_Theory}%
\begin{APACrefauthors}%
Ryan, R\BPBI M.%
\BCBT {}\ \BBA {} Deci, E\BPBI L.%
\end{APACrefauthors}%
\unskip\
\newblock
\APACrefYearMonthDay{2000}{}{}.
\newblock
{\BBOQ}\APACrefatitle {{Self-Determination Theory and the Facilitation of
  Intrinsic Motivation, Social Development, and Well-Being}}
  {{Self-Determination Theory and the Facilitation of Intrinsic Motivation,
  Social Development, and Well-Being}}.{\BBCQ}
\newblock
\APACjournalVolNumPages{{American Psychologist}}{55}{1}{68-78}.
\PrintBackRefs{\CurrentBib}

\bibitem [\protect \citeauthoryear {%
Salecha%
\ \protect \BOthers {.}}{%
Salecha%
\ \protect \BOthers {.}}{%
{\protect \APACyear {2024}}%
}]{%
Social_Desirability_Biases_Big_Five}
\APACinsertmetastar {%
Social_Desirability_Biases_Big_Five}%
\begin{APACrefauthors}%
Salecha, A.%
, Ireland, M\BPBI E.%
, Subrahmanya, S.%
, Sedoc, J.%
, Ungar, L\BPBI H.%
\BCBL {}\ \BBA {} Eichstaedt, J\BPBI C.%
\end{APACrefauthors}%
\unskip\
\newblock
\APACrefYearMonthDay{2024}{}{}.
\newblock
{\BBOQ}\APACrefatitle {{Large Language Models Display Human-like Social
  Desirability Biases in Big Five Personality Surveys}} {{Large Language Models
  Display Human-like Social Desirability Biases in Big Five Personality
  Surveys}}.{\BBCQ}
\newblock
\APACjournalVolNumPages{{PNAS Nexus}}{3}{12}{pgae533}.
\PrintBackRefs{\CurrentBib}

\bibitem [\protect \citeauthoryear {%
Serapio-Garc{\'i}a%
\ \protect \BOthers {.}}{%
Serapio-Garc{\'i}a%
\ \protect \BOthers {.}}{%
{\protect \APACyear {2025}}%
}]{%
Psychometric_Framework_Personality_LLMs}
\APACinsertmetastar {%
Psychometric_Framework_Personality_LLMs}%
\begin{APACrefauthors}%
Serapio-Garc{\'i}a, G.%
, Safdari, M.%
, Crepy, C.%
, Sun, L.%
, Fitz, S.%
, Romero, P.%
\BDBL {}Matari{\'c}, M.%
\end{APACrefauthors}%
\unskip\
\newblock
\APACrefYearMonthDay{2025}{}{}.
\newblock
{\BBOQ}\APACrefatitle {{A Psychometric Framework for Evaluating and Shaping
  Personality Traits in Large Language Models}} {{A Psychometric Framework for
  Evaluating and Shaping Personality Traits in Large Language Models}}.{\BBCQ}
\newblock
\APACjournalVolNumPages{{Nature Machine Intelligence}}{7}{12}{1954-1968}.
\PrintBackRefs{\CurrentBib}

\bibitem [\protect \citeauthoryear {%
Seth%
}{%
Seth%
}{%
{\protect \APACyear {2013}}%
}]{%
Interoceptive_Inference_Emotion_and_the_Embodied_Self}
\APACinsertmetastar {%
Interoceptive_Inference_Emotion_and_the_Embodied_Self}%
\begin{APACrefauthors}%
Seth, A\BPBI K.%
\end{APACrefauthors}%
\unskip\
\newblock
\APACrefYearMonthDay{2013}{}{}.
\newblock
{\BBOQ}\APACrefatitle {{Interoceptive Inference, Emotion, and the Embodied
  Self}} {{Interoceptive Inference, Emotion, and the Embodied Self}}.{\BBCQ}
\newblock
\APACjournalVolNumPages{{Trends in Cognitive Sciences}}{17}{11}{565-573}.
\PrintBackRefs{\CurrentBib}

\bibitem [\protect \citeauthoryear {%
Silverman%
, Johns%
, Cornwell%
\BCBL {}\ \BBA {} O'Brien%
}{%
Silverman%
\ \protect \BOthers {.}}{%
{\protect \APACyear {2006}}%
}]{%
Human_Behavior_Models_PMFserv}
\APACinsertmetastar {%
Human_Behavior_Models_PMFserv}%
\begin{APACrefauthors}%
Silverman, B\BPBI G.%
, Johns, M.%
, Cornwell, J.%
\BCBL {}\ \BBA {} O'Brien, K.%
\end{APACrefauthors}%
\unskip\
\newblock
\APACrefYearMonthDay{2006}{}{}.
\newblock
{\BBOQ}\APACrefatitle {{Human Behavior Models for Agents in Simulators and
  Games: Part I: Enabling Science with PMFserv}} {{Human Behavior Models for
  Agents in Simulators and Games: Part I: Enabling Science with
  PMFserv}}.{\BBCQ}
\newblock
\APACjournalVolNumPages{{Presence: Teleoperators and Virtual
  Environments}}{15}{2}{139-162}.
\PrintBackRefs{\CurrentBib}

\bibitem [\protect \citeauthoryear {%
S{\"u}hr%
, Dorner%
, Samadi%
\BCBL {}\ \BBA {} Kelava%
}{%
S{\"u}hr%
\ \protect \BOthers {.}}{%
{\protect \APACyear {2023}}%
}]{%
Challenging_Validity_Personality_Tests}
\APACinsertmetastar {%
Challenging_Validity_Personality_Tests}%
\begin{APACrefauthors}%
S{\"u}hr, T.%
, Dorner, F\BPBI E.%
, Samadi, S.%
\BCBL {}\ \BBA {} Kelava, A.%
\end{APACrefauthors}%
\unskip\
\newblock
\APACrefYearMonthDay{2023}{}{}.
\newblock
{\BBOQ}\APACrefatitle {{Challenging the Validity of Personality Tests for Large
  Language Models}} {{Challenging the Validity of Personality Tests for Large
  Language Models}}.{\BBCQ}
\newblock
\APACjournalVolNumPages{{ArXiv}}{2311.05297}{}{}.
\PrintBackRefs{\CurrentBib}

\bibitem [\protect \citeauthoryear {%
Sumers%
, Yao%
, Narasimhan%
\BCBL {}\ \BBA {} Griffiths%
}{%
Sumers%
\ \protect \BOthers {.}}{%
{\protect \APACyear {2024}}%
}]{%
Cognitive_Architectures_Language_Agents}
\APACinsertmetastar {%
Cognitive_Architectures_Language_Agents}%
\begin{APACrefauthors}%
Sumers, T\BPBI R.%
, Yao, S.%
, Narasimhan, K.%
\BCBL {}\ \BBA {} Griffiths, T\BPBI L.%
\end{APACrefauthors}%
\unskip\
\newblock
\APACrefYearMonthDay{2024}{}{}.
\newblock
{\BBOQ}\APACrefatitle {{Cognitive Architectures for Language Agents}}
  {{Cognitive Architectures for Language Agents}}.{\BBCQ}
\newblock
\APACjournalVolNumPages{{Transactions on Machine Learning Research}}{}{}{}.
\PrintBackRefs{\CurrentBib}

\bibitem [\protect \citeauthoryear {%
tse Huang%
\ \protect \BOthers {.}}{%
tse Huang%
\ \protect \BOthers {.}}{%
{\protect \APACyear {2024}}%
}]{%
Humanity_Conversational_AI_PsychoBench}
\APACinsertmetastar {%
Humanity_Conversational_AI_PsychoBench}%
\begin{APACrefauthors}%
tse Huang, J.%
, Wang, W.%
, Li, E\BPBI J.%
, Lam, M\BPBI H.%
, Ren, S.%
, Yuan, Y.%
\BDBL {}Lyu, M\BPBI R.%
\end{APACrefauthors}%
\unskip\
\newblock
\APACrefYearMonthDay{2024}{}{}.
\newblock
{\BBOQ}\APACrefatitle {{On the Humanity of Conversational AI: Evaluating the
  Psychological Portrayal of LLMs}} {{On the Humanity of Conversational AI:
  Evaluating the Psychological Portrayal of LLMs}}.{\BBCQ}
\newblock
\BIn{} \APACrefbtitle {{Proceedings of the Twelfth International Conference on
  Learning Representations}.} {{Proceedings of the Twelfth International
  Conference on Learning Representations}.}
\PrintBackRefs{\CurrentBib}

\bibitem [\protect \citeauthoryear {%
Tulving%
}{%
Tulving%
}{%
{\protect \APACyear {1972}}%
}]{%
Episodic_and_Semantic_Memory}
\APACinsertmetastar {%
Episodic_and_Semantic_Memory}%
\begin{APACrefauthors}%
Tulving, E.%
\end{APACrefauthors}%
\unskip\
\newblock
\APACrefYearMonthDay{1972}{}{}.
\newblock
{\BBOQ}\APACrefatitle {{Episodic and Semantic Memory}} {{Episodic and Semantic
  Memory}}.{\BBCQ}
\newblock
\BIn{} E.~Tulving\ \BBA {} W.~Donaldson\ (\BEDS), \APACrefbtitle {{Organization
  of Memory}} {{Organization of Memory}}\ (\BPG~381-403).
\newblock
\APACaddressPublisher{}{{Academic Press}}.
\PrintBackRefs{\CurrentBib}

\bibitem [\protect \citeauthoryear {%
Vaid%
\ \BBA {} Whillans%
}{%
Vaid%
\ \BBA {} Whillans%
}{%
{\protect \APACyear {2026}}%
}]{%
Benchmarking_Psychological_Dynamics}
\APACinsertmetastar {%
Benchmarking_Psychological_Dynamics}%
\begin{APACrefauthors}%
Vaid, S\BPBI S.%
\BCBT {}\ \BBA {} Whillans, A\BPBI V.%
\end{APACrefauthors}%
\unskip\
\newblock
\APACrefYearMonthDay{2026}{}{}.
\newblock
{\BBOQ}\APACrefatitle {{Benchmarking Psychological Dynamics in Generative
  Agents}} {{Benchmarking Psychological Dynamics in Generative Agents}}.{\BBCQ}
\newblock
\APACjournalVolNumPages{{ArXiv}}{2610.04246}{}{}.
\PrintBackRefs{\CurrentBib}

\bibitem [\protect \citeauthoryear {%
Videla%
\ \protect \BOthers {.}}{%
Videla%
\ \protect \BOthers {.}}{%
{\protect \APACyear {2026}}%
}]{%
Embodiment_as_Mirage}
\APACinsertmetastar {%
Embodiment_as_Mirage}%
\begin{APACrefauthors}%
Videla, R.%
, Aros, M\BPBI B.%
, Cerpa, C.%
, Wachter, T.%
, Rodriguez, C.%
, Gonz{\'a}lez, M\BPBI J.%
\BDBL {}Parada, F.%
\end{APACrefauthors}%
\unskip\
\newblock
\APACrefYearMonthDay{2026}{}{}.
\newblock
{\BBOQ}\APACrefatitle {{Embodiment as Mirage: The Limits of Artificial
  Intelligence in Contrast to Human Cognition}} {{Embodiment as Mirage: The
  Limits of Artificial Intelligence in Contrast to Human Cognition}}.{\BBCQ}
\newblock
\APACjournalVolNumPages{{IOP Conference Series: Materials Science and
  Engineering}}{1343}{1}{012010}.
\PrintBackRefs{\CurrentBib}

\bibitem [\protect \citeauthoryear {%
Walker%
\ \BBA {} Diforio%
}{%
Walker%
\ \BBA {} Diforio%
}{%
{\protect \APACyear {1997}}%
}]{%
Schizophrenia_A_Neural_Diathesis-Stress_Model}
\APACinsertmetastar {%
Schizophrenia_A_Neural_Diathesis-Stress_Model}%
\begin{APACrefauthors}%
Walker, E\BPBI F.%
\BCBT {}\ \BBA {} Diforio, D.%
\end{APACrefauthors}%
\unskip\
\newblock
\APACrefYearMonthDay{1997}{}{}.
\newblock
{\BBOQ}\APACrefatitle {{Schizophrenia: A Neural Diathesis-Stress Model}}
  {{Schizophrenia: A Neural Diathesis-Stress Model}}.{\BBCQ}
\newblock
\APACjournalVolNumPages{{Psychological Review}}{104}{4}{667-685}.
\PrintBackRefs{\CurrentBib}

\bibitem [\protect \citeauthoryear {%
A.~Wang%
, Morgenstern%
\BCBL {}\ \BBA {} Dickerson%
}{%
A.~Wang%
\ \protect \BOthers {.}}{%
{\protect \APACyear {2025}}%
}]{%
Misportray_and_Flatten_Identity_Groups}
\APACinsertmetastar {%
Misportray_and_Flatten_Identity_Groups}%
\begin{APACrefauthors}%
Wang, A.%
, Morgenstern, J.%
\BCBL {}\ \BBA {} Dickerson, J\BPBI P.%
\end{APACrefauthors}%
\unskip\
\newblock
\APACrefYearMonthDay{2025}{}{}.
\newblock
{\BBOQ}\APACrefatitle {{Large Language Models That Replace Human Participants
  Can Harmfully Misportray and Flatten Identity Groups}} {{Large Language
  Models That Replace Human Participants Can Harmfully Misportray and Flatten
  Identity Groups}}.{\BBCQ}
\newblock
\APACjournalVolNumPages{{Nature Machine Intelligence}}{7}{3}{400-411}.
\PrintBackRefs{\CurrentBib}

\bibitem [\protect \citeauthoryear {%
R.~Wang%
\ \protect \BOthers {.}}{%
R.~Wang%
\ \protect \BOthers {.}}{%
{\protect \APACyear {2024}}%
}]{%
PATIENT_Psi_Simulate_Patients}
\APACinsertmetastar {%
PATIENT_Psi_Simulate_Patients}%
\begin{APACrefauthors}%
Wang, R.%
, Milani, S.%
, Chiu, J\BPBI C.%
, Zhi, J.%
, Eack, S\BPBI M.%
, Labrum, T.%
\BDBL {}Chen, Z\BPBI Z.%
\end{APACrefauthors}%
\unskip\
\newblock
\APACrefYearMonthDay{2024}{}{}.
\newblock
{\BBOQ}\APACrefatitle {{PATIENT-$\Psi$: Using Large Language Models to Simulate
  Patients for Training Mental Health Professionals}} {{PATIENT-$\Psi$: Using
  Large Language Models to Simulate Patients for Training Mental Health
  Professionals}}.{\BBCQ}
\newblock
\BIn{} \APACrefbtitle {{Proceedings of the 2024 Conference on Empirical Methods
  in Natural Language Processing}} {{Proceedings of the 2024 Conference on
  Empirical Methods in Natural Language Processing}}\ (\BPG~12772-12797).
\PrintBackRefs{\CurrentBib}

\bibitem [\protect \citeauthoryear {%
Y.~Wang%
, Chen%
, Zhong%
, Ma%
\BCBL {}\ \BBA {} Wang%
}{%
Y.~Wang%
\ \protect \BOthers {.}}{%
{\protect \APACyear {2025}}%
}]{%
Simulating_Human_like_Daily_Activities}
\APACinsertmetastar {%
Simulating_Human_like_Daily_Activities}%
\begin{APACrefauthors}%
Wang, Y.%
, Chen, Y.%
, Zhong, F.%
, Ma, L.%
\BCBL {}\ \BBA {} Wang, Y.%
\end{APACrefauthors}%
\unskip\
\newblock
\APACrefYearMonthDay{2025}{}{}.
\newblock
{\BBOQ}\APACrefatitle {{Simulating Human-like Daily Activities with
  Desire-driven Autonomy}} {{Simulating Human-like Daily Activities with
  Desire-driven Autonomy}}.{\BBCQ}
\newblock
\BIn{} \APACrefbtitle {{Proceedings of the Thirteenth International Conference
  on Learning Representations}.} {{Proceedings of the Thirteenth International
  Conference on Learning Representations}.}
\PrintBackRefs{\CurrentBib}

\bibitem [\protect \citeauthoryear {%
Z.~Wang%
, Chiu%
\BCBL {}\ \BBA {} Chiu%
}{%
Z.~Wang%
\ \protect \BOthers {.}}{%
{\protect \APACyear {2023}}%
}]{%
Humanoid_Agents_Platform}
\APACinsertmetastar {%
Humanoid_Agents_Platform}%
\begin{APACrefauthors}%
Wang, Z.%
, Chiu, Y\BPBI Y.%
\BCBL {}\ \BBA {} Chiu, Y\BPBI C.%
\end{APACrefauthors}%
\unskip\
\newblock
\APACrefYearMonthDay{2023}{}{}.
\newblock
{\BBOQ}\APACrefatitle {{Humanoid Agents: Platform for Simulating Human-like
  Generative Agents}} {{Humanoid Agents: Platform for Simulating Human-like
  Generative Agents}}.{\BBCQ}
\newblock
\BIn{} \APACrefbtitle {{Proceedings of the 2023 Conference on Empirical Methods
  in Natural Language Processing: System Demonstrations}} {{Proceedings of the
  2023 Conference on Empirical Methods in Natural Language Processing: System
  Demonstrations}}\ (\BPG~167-176).
\PrintBackRefs{\CurrentBib}

\bibitem [\protect \citeauthoryear {%
Warriner%
, Kuperman%
\BCBL {}\ \BBA {} Brysbaert%
}{%
Warriner%
\ \protect \BOthers {.}}{%
{\protect \APACyear {2013}}%
}]{%
Norms_of_Valence_Arousal_and_Dominance}
\APACinsertmetastar {%
Norms_of_Valence_Arousal_and_Dominance}%
\begin{APACrefauthors}%
Warriner, A\BPBI B.%
, Kuperman, V.%
\BCBL {}\ \BBA {} Brysbaert, M.%
\end{APACrefauthors}%
\unskip\
\newblock
\APACrefYearMonthDay{2013}{}{}.
\newblock
{\BBOQ}\APACrefatitle {{Norms of Valence, Arousal, and Dominance for 13,915
  English Lemmas}} {{Norms of Valence, Arousal, and Dominance for 13,915
  English Lemmas}}.{\BBCQ}
\newblock
\APACjournalVolNumPages{{Behavior Research Methods}}{45}{4}{1191-1207}.
\PrintBackRefs{\CurrentBib}

\bibitem [\protect \citeauthoryear {%
Wechsler%
}{%
Wechsler%
}{%
{\protect \APACyear {2008}}%
}]{%
Wechsler_Adult_Intelligence_Scale_Fourth_Edition}
\APACinsertmetastar {%
Wechsler_Adult_Intelligence_Scale_Fourth_Edition}%
\begin{APACrefauthors}%
Wechsler, D.%
\end{APACrefauthors}%
\unskip\
\newblock
\APACrefYear{2008}.
\newblock
\APACrefbtitle {{Wechsler Adult Intelligence Scale--Fourth Edition}} {{Wechsler
  Adult Intelligence Scale--Fourth Edition}}.
\newblock
\APACaddressPublisher{{San Antonio, TX}}{{Pearson}}.
\PrintBackRefs{\CurrentBib}

\bibitem [\protect \citeauthoryear {%
Wixted%
\ \BBA {} Ebbesen%
}{%
Wixted%
\ \BBA {} Ebbesen%
}{%
{\protect \APACyear {1991}}%
}]{%
On_the_Form_of_Forgetting}
\APACinsertmetastar {%
On_the_Form_of_Forgetting}%
\begin{APACrefauthors}%
Wixted, J\BPBI T.%
\BCBT {}\ \BBA {} Ebbesen, E\BPBI B.%
\end{APACrefauthors}%
\unskip\
\newblock
\APACrefYearMonthDay{1991}{}{}.
\newblock
{\BBOQ}\APACrefatitle {{On the Form of Forgetting}} {{On the Form of
  Forgetting}}.{\BBCQ}
\newblock
\APACjournalVolNumPages{{Psychological Science}}{2}{6}{409-415}.
\PrintBackRefs{\CurrentBib}

\bibitem [\protect \citeauthoryear {%
Wu%
\ \protect \BOthers {.}}{%
Wu%
\ \protect \BOthers {.}}{%
{\protect \APACyear {2025}}%
}]{%
Embracing_Imperfection_Simulating_Students}
\APACinsertmetastar {%
Embracing_Imperfection_Simulating_Students}%
\begin{APACrefauthors}%
Wu, T.%
, Chen, J.%
, Lin, W.%
, Li, M.%
, Zhu, Y.%
, Li, A.%
\BDBL {}Wu, F.%
\end{APACrefauthors}%
\unskip\
\newblock
\APACrefYearMonthDay{2025}{}{}.
\newblock
{\BBOQ}\APACrefatitle {{Embracing Imperfection: Simulating Students with
  Diverse Cognitive Levels Using LLM-based Agents}} {{Embracing Imperfection:
  Simulating Students with Diverse Cognitive Levels Using LLM-based
  Agents}}.{\BBCQ}
\newblock
\APACjournalVolNumPages{{ArXiv}}{2505.19997}{}{}.
\PrintBackRefs{\CurrentBib}

\bibitem [\protect \citeauthoryear {%
Xie%
\ \protect \BOthers {.}}{%
Xie%
\ \protect \BOthers {.}}{%
{\protect \APACyear {2025}}%
}]{%
Human_Simulacra_Personification}
\APACinsertmetastar {%
Human_Simulacra_Personification}%
\begin{APACrefauthors}%
Xie, Q.%
, Feng, Q.%
, Zhang, T.%
, Li, Q.%
, Yang, L.%
, Zhang, Y.%
\BDBL {}Zhang, Y.%
\end{APACrefauthors}%
\unskip\
\newblock
\APACrefYearMonthDay{2025}{}{}.
\newblock
{\BBOQ}\APACrefatitle {{Human Simulacra: Benchmarking the Personification of
  Large Language Models}} {{Human Simulacra: Benchmarking the Personification
  of Large Language Models}}.{\BBCQ}
\newblock
\BIn{} \APACrefbtitle {{Proceedings of the Thirteenth International Conference
  on Learning Representations}.} {{Proceedings of the Thirteenth International
  Conference on Learning Representations}.}
\PrintBackRefs{\CurrentBib}

\bibitem [\protect \citeauthoryear {%
Yerkes%
\ \BBA {} Dodson%
}{%
Yerkes%
\ \BBA {} Dodson%
}{%
{\protect \APACyear {1908}}%
}]{%
The_Relation_of_Strength_of_Stimulus}
\APACinsertmetastar {%
The_Relation_of_Strength_of_Stimulus}%
\begin{APACrefauthors}%
Yerkes, R\BPBI M.%
\BCBT {}\ \BBA {} Dodson, J\BPBI D.%
\end{APACrefauthors}%
\unskip\
\newblock
\APACrefYearMonthDay{1908}{}{}.
\newblock
{\BBOQ}\APACrefatitle {{The Relation of Strength of Stimulus to Rapidity of
  Habit-Formation}} {{The Relation of Strength of Stimulus to Rapidity of
  Habit-Formation}}.{\BBCQ}
\newblock
\APACjournalVolNumPages{{Journal of Comparative Neurology and
  Psychology}}{18}{5}{459-482}.
\PrintBackRefs{\CurrentBib}

\bibitem [\protect \citeauthoryear {%
Zhang%
, Xiang%
, Xie%
, Liu%
\BCBL {}\ \BBA {} Song%
}{%
Zhang%
\ \protect \BOthers {.}}{%
{\protect \APACyear {2026}}%
}]{%
PersMem_Internalizing_Personality}
\APACinsertmetastar {%
PersMem_Internalizing_Personality}%
\begin{APACrefauthors}%
Zhang, H.%
, Xiang, Z.%
, Xie, W.%
, Liu, S.%
\BCBL {}\ \BBA {} Song, S.%
\end{APACrefauthors}%
\unskip\
\newblock
\APACrefYearMonthDay{2026}{}{}.
\newblock
{\BBOQ}\APACrefatitle {{PersMem: Internalizing Personality into Dual-Pathway
  Memory for LLM Agents}} {{PersMem: Internalizing Personality into
  Dual-Pathway Memory for LLM Agents}}.{\BBCQ}
\newblock
\APACjournalVolNumPages{{ArXiv}}{2609.34372}{}{}.
\PrintBackRefs{\CurrentBib}

\bibitem [\protect \citeauthoryear {%
Zhong%
, Guo%
, Gao%
, Ye%
\BCBL {}\ \BBA {} Wang%
}{%
Zhong%
\ \protect \BOthers {.}}{%
{\protect \APACyear {2024}}%
}]{%
MemoryBank_Enhancing_LLMs}
\APACinsertmetastar {%
MemoryBank_Enhancing_LLMs}%
\begin{APACrefauthors}%
Zhong, W.%
, Guo, L.%
, Gao, Q.%
, Ye, H.%
\BCBL {}\ \BBA {} Wang, Y.%
\end{APACrefauthors}%
\unskip\
\newblock
\APACrefYearMonthDay{2024}{}{}.
\newblock
{\BBOQ}\APACrefatitle {{MemoryBank: Enhancing Large Language Models with
  Long-Term Memory}} {{MemoryBank: Enhancing Large Language Models with
  Long-Term Memory}}.{\BBCQ}
\newblock
\BIn{} \APACrefbtitle {{Proceedings of the AAAI Conference on Artificial
  Intelligence}} {{Proceedings of the AAAI Conference on Artificial
  Intelligence}}\ (\BVOL~38, \BPG~19724-19731).
\PrintBackRefs{\CurrentBib}

\end{thebibliography}

\end{document}